\documentclass[10pt,twocolumn,letterpaper]{article}
\PassOptionsToPackage{table}{xcolor}
\usepackage[pagenumbers]{cvpr}
\usepackage[T1]{fontenc}
\usepackage[english]{babel}
\usepackage{microtype}
\usepackage{array,float,needspace,balance,fancyhdr}
\usepackage{placeins}
\usepackage{amsmath,amssymb,bm,booktabs,graphicx}
\graphicspath{{./}{outputs/pipeline/}{outputs/normal_fusion_process/}{outputs/plane_evolution_clay/}{outputs/whu_ablation_20261024/}{outputs/whu_qualitative_comparison/}}
\usepackage{xcolor}
\definecolor{cvprblue}{rgb}{0.21,0.49,0.74}
\usepackage[breaklinks,colorlinks,allcolors=cvprblue]{hyperref}
\usepackage[capitalize]{cleveref}
\def\confName{CVPR}
\def\confYear{2027}
\newcommand{\Norm}{\operatorname{normalize}}

\title{DPG-MVS: Decoupled Plane-Graph Propagation for Aerial Multi-View Stereo}
\author{%
Zhihua Hu \quad Min Yao \quad Kao Zhang \quad Ming Li \quad Quan Wu\\
Xin Ding \quad Zhenglong Ding \quad Feng Jiang \quad Yuxuan Liu\thanks{Corresponding author.}\\
\normalsize Nanjing University of Information Science and Technology
}
\begin{document}
\maketitle
\begin{abstract}
Urban aerial multi-view stereo (MVS) requires coherent reconstruction of large planar surfaces while preserving fine geometric details in complex regions. However, weakly textured roofs provide limited evidence for pixel-wise matching, while indiscriminate use of planar constraints may oversmooth boundaries and non-planar details. Moreover, reliable regional plane propagation is challenging because neighboring hypotheses may not adequately explain the target region, and depth and surface orientation may require different neighborhood support. To address these challenges, we propose DPG-MVS, a target-aligned framework that combines decoupled plane-graph propagation with reliability-guided pixel--plane selection. Specifically, we evaluate neighboring plane hypotheses on the same target region and align their depths through target centroid-ray intersection, then aggregate depth and normals using independent learned gates. To preserve details where planar assumptions are unreliable, we combine learned plane confidence with multi-view geometric consistency to selectively adopt plane-derived depth while retaining pixel-wise estimates elsewhere. Experiments on WHU-MVS and ENRICH-Aerial demonstrate the lowest full-image MAE and RMSE among the compared methods. Relative to PatchmatchNet on WHU-MVS, DPG-MVS reduces full-image and planar-region MAE by 16.9\% and 31.0\%, respectively. Controlled analyses further show that plane propagation improves regional geometry, while reliability-guided selection maintains depth accuracy in non-planar regions.
\end{abstract}

\section{Introduction}
Urban aerial multi-view stereo (MVS) is essential for large-scale 3D city reconstruction. However, urban scenes exhibit considerable geometric heterogeneity: extensive man-made surfaces, such as building roofs, are often weakly textured but structurally regular, whereas vegetation, roof ridges, and object boundaries contain irregular geometry and abrupt discontinuities. These regions impose different requirements on depth estimation. Weakly textured planar surfaces benefit from spatially coherent structural constraints, while complex regions require sufficient flexibility to preserve local geometric variations. Reconciling regional structural consistency with local geometric fidelity therefore remains an important challenge for urban aerial MVS.

Learning-based MVS methods have advanced depth estimation through multi-view feature matching, cost-volume regularization, and iterative hypothesis propagation~\cite{yao2018mvsnet,gu2020cascade,wang2021patchmatchnet}. Nevertheless, weakly textured surfaces may still provide insufficient matching evidence for accurate pixel-wise depth estimation. Slanted-plane models, multi-scale consistency, and ambiguity-aware propagation improve matching in weakly textured regions~\cite{bleyer2011patchmatch,xu2019acmm,xu2020marmvs}. Explicit planar representations have been explored to exploit structural regularity beyond individual pixels~\cite{xu2020acmp,liu2022planemvs,hu2021imgtr}. While regional planar geometry can improve structural consistency, inaccurate or spatially overextended plane hypotheses may introduce distortions in non-planar regions and near geometric boundaries. These observations reveal the complementary strengths of pixel-wise estimation and regional planar modeling: the former accommodates local geometric variations, whereas the latter provides coherent structural constraints where planar assumptions are reliable.

\begin{figure}[!tb]
 \centering
 \includegraphics[width=\columnwidth]{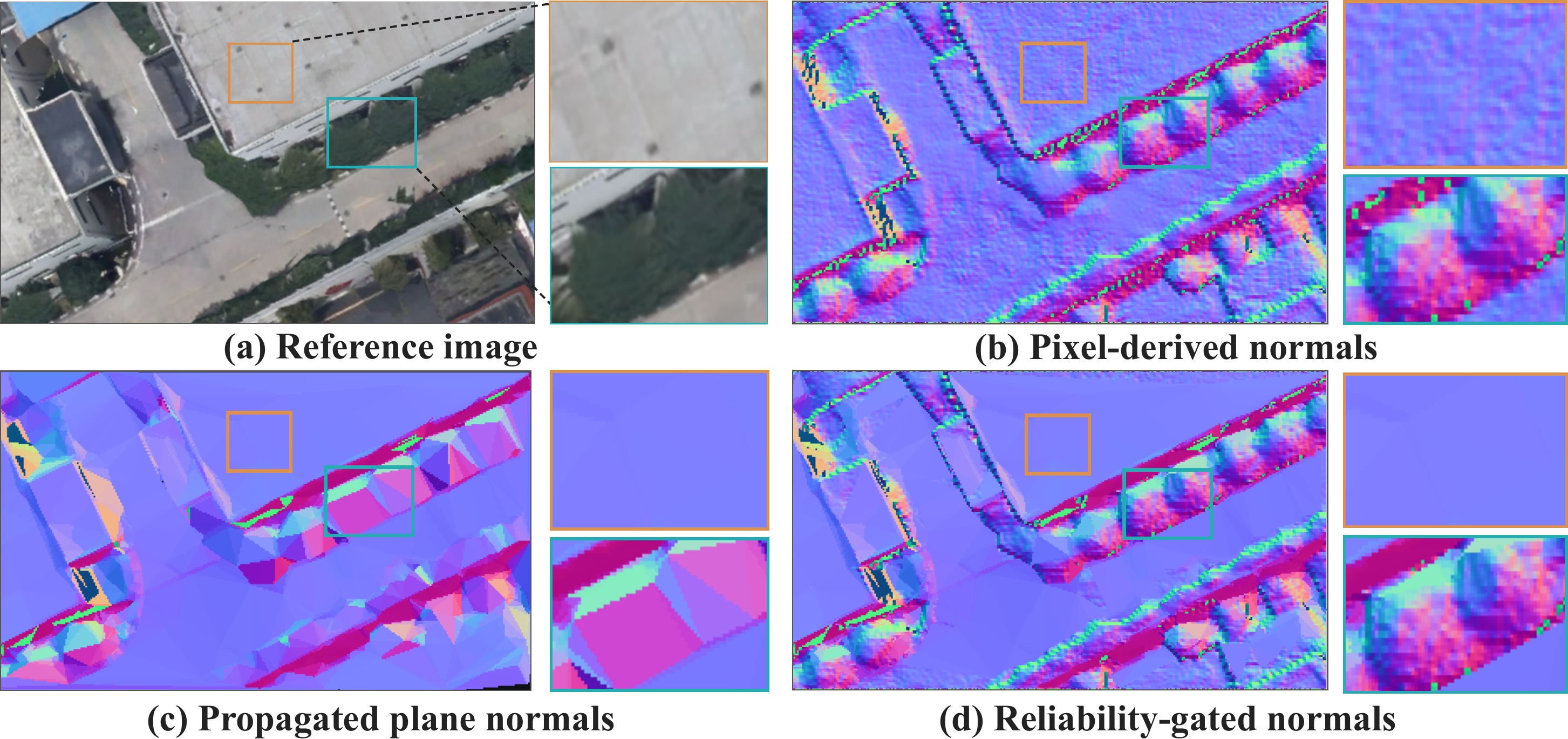}
 \caption{Complementarity of pixel-wise and regional planar geometry. (a) Reference image. (b) Pixel-derived normals. (c) Propagated plane normals. (d) Reliability-gated normals. Orange and cyan boxes mark roof and vegetation close-ups, respectively.}
 \label{fig:normal_fusion_process}
\end{figure}

Effectively exploiting this complementarity raises two key challenges. First, reliable regional geometry requires geometrically consistent plane propagation. A neighboring plane that explains its own region may not adequately describe the target region. Moreover, depths associated with different region centroids are defined along different camera rays and therefore require a common target reference before aggregation. Plane depth and orientation may also exhibit different neighborhood relationships: parallel surfaces can share similar normals at different depths, while intersecting surfaces may have different orientations near a common boundary. Consequently, regional plane propagation should account for target-specific evidence while allowing independent aggregation of depth and normal information. Second, planar constraints must be adopted selectively, since even accurately estimated planes may be unsuitable for neighboring vegetation or other geometrically complex regions.

To address these challenges, we propose DPG-MVS, which combines pixel-wise depth estimation with target-aligned decoupled plane-graph propagation and reliability-guided pixel--plane selection. Pixel-wise PatchMatch depths initialize explicit planes over triangular image regions. Candidate planes are evaluated using multi-view evidence over a common target region, and their induced depths are aligned through target centroid-ray intersection. Separate learned gates aggregate depth and orientation, allowing different neighborhood support. Reliability-guided selection then adopts plane-derived depth where supported and retains pixel-wise estimates elsewhere.

As illustrated in \cref{fig:normal_fusion_process}, regional planes provide coherent roof orientations, while pixel-wise estimates retain local variations in vegetation. Experiments on WHU-MVS and ENRICH-Aerial show improved full-image and planar-region depth accuracy. Controlled comparisons further show that reliability-guided selection preserves average depth accuracy in non-planar regions.

Our main contributions are summarized as follows:
\begin{itemize}
 \item We present a geometry-aware aerial MVS framework that combines pixel-level depth hypothesis propagation with explicit region-level plane reasoning, enabling the complementary use of regional structural constraints and local geometric estimates.
 \item We propose a target-aligned decoupled plane-graph propagation mechanism that re-evaluates neighboring plane hypotheses over the target region, aligns their induced depths through centroid-ray intersection, and independently aggregates depth and normal information for reliable regional geometry refinement.
 \item We develop a reliability-guided pixel--plane selection mechanism that adaptively adopts regional planar geometry based on learned confidence and multi-view consistency. Experiments show improved planar-region and full-image depth accuracy while maintaining non-planar depth accuracy.
\end{itemize}

\section{Related Work}
\paragraph{Learning-based Multi-View Stereo.}
Learning-based MVS estimates depth using recurrent~\cite{yao2019rmvsnet} or coarse-to-fine cost volumes~\cite{yang2020cvpmvsnet,cheng2020ucsnet}. Iterative methods learn hypothesis propagation~\cite{wang2021patchmatchnet,lee2021patchmatchrl}, depth probabilities~\cite{wang2022itermvs}, or dynamic cost volumes~\cite{wang2022effimvs}. Epipolar interactions~\cite{liu2023etmvsnet} and Transformer representations~\cite{ding2022transmvsnet,cao2022mvsformer,cao2024mvsformerpp} improve cross-view matching, while DiffMVS uses confidence-aware diffusion~\cite{wang2025diffmvs}.

\paragraph{Explicit Geometry in Multi-View Reconstruction.}
Planar geometry provides structural cues for weakly textured surfaces. Planar priors guide PatchMatch optimization~\cite{xu2020acmp,romanoni2019tapa,xu2022acmmp,ren2023hpmmvs}, while PlaneMVS uses slanted-plane hypotheses for multi-view plane estimation~\cite{liu2022planemvs}. For urban scenes, IMGTR constructs adaptive image triangulations and optimizes the associated regional planes under photometric and inter-region geometric constraints~\cite{hu2021imgtr}. RA-MVSNet learns surface structure through point-to-surface distance supervision~\cite{zhang2023ramvsnet}. Related surface reconstruction approaches use oriented planar Gaussian disks, as in 2D Gaussian Splatting~\cite{huang2024_2dgs}, or directly optimize 3D plane primitives through depth and normal rendering, as in PlanarSplatting~\cite{tan2025planarsplatting}.

\paragraph{Geometry-Guided Propagation and Reliability.}
Graph-based regularization jointly refines depth and estimates normals~\cite{rossi2020graphdepth}. Geometric consistency guides the use of neighboring information in depth estimation. GeoMVSNet uses coarse-scale geometry to improve subsequent matching~\cite{zhang2023geomvsnet}, while GoMVS uses surface normals to align depth-hypothesis spaces before aggregating neighboring costs~\cite{wu2024gomvs}. For aerial imagery, ADR-MVS combines adaptive depth-range inference with normal-guided cost aggregation~\cite{liu2025adrmvs}. Complementary studies address unreliable predictions through confidence estimation: Vis-MVSNet models matching uncertainty~\cite{zhang2020vismvsnet}, DeepC-MVS predicts confidence for depth filtering and refinement~\cite{kuhn2020deepcmvs}, and FuS-MVSNet uses confidence to select between monocular and multi-view depth estimates~\cite{zhang2025fusmvsnet}. In contrast to normal-guided cost aggregation, DPG-MVS propagates explicit regional plane geometry, evaluating candidate planes on the target region and learning separate weights for their depth and orientation contributions.

\section{Method}
\subsection{Pixel--plane framework}
\label{sec:overview}
\begin{figure}[!htb]
    \centering
    \includegraphics[width=\columnwidth]{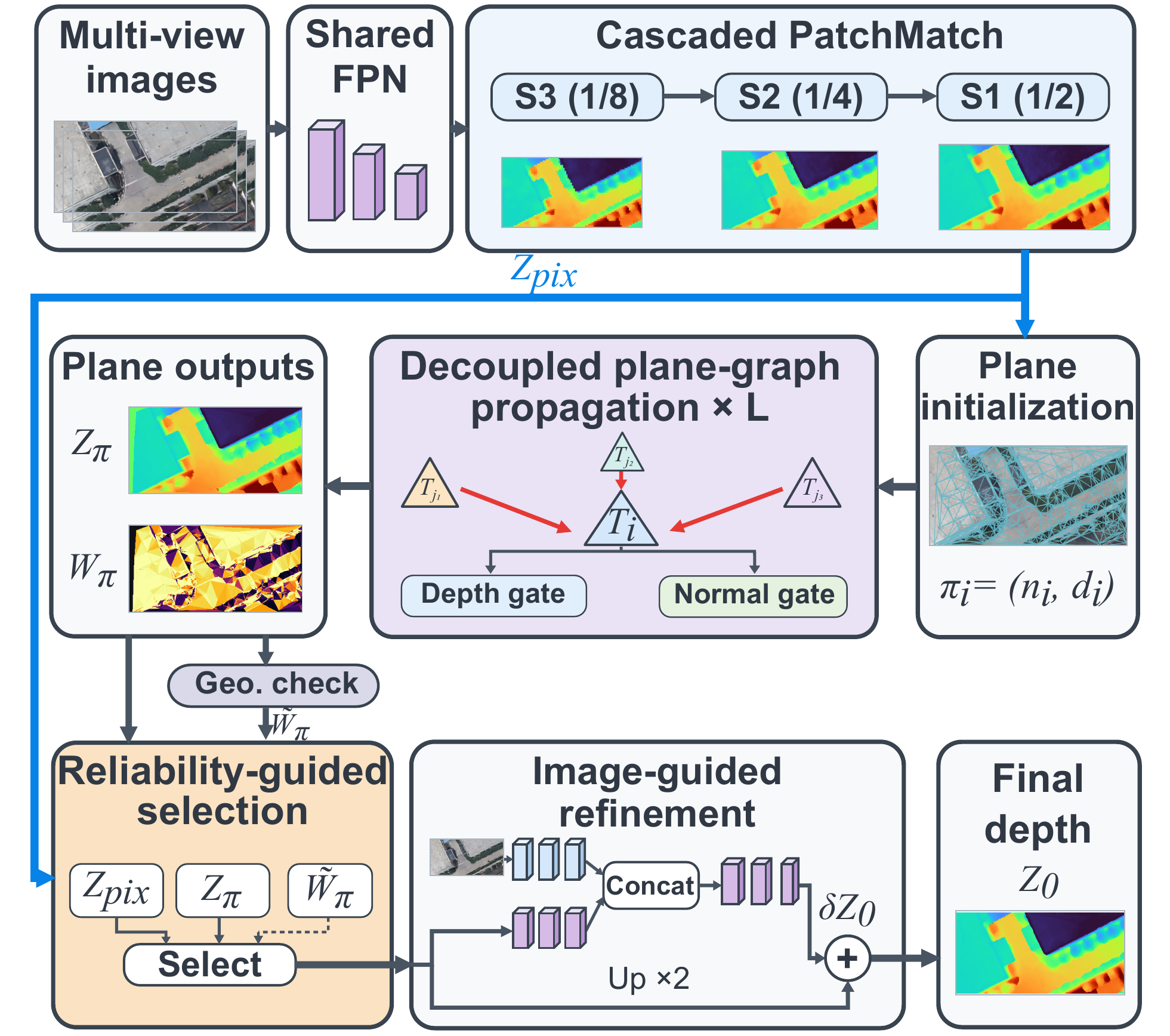}
    \caption{Overview of DPG-MVS. Cascaded PatchMatch depth initializes regional planes, which are refined by decoupled plane-graph propagation. Reliability-guided selection chooses between plane-derived and pixel-wise depths before image-guided refinement.}
    \label{fig:framework}
\end{figure}

Given a reference image $I_r$, source images $\{I_v\}_{v=1}^{V}$, and calibrated cameras, DPG-MVS combines pixel-wise depth estimation with regional plane reasoning, as illustrated in \cref{fig:framework}. A shared feature pyramid network~\cite{lin2017fpn} and cascaded PatchMatch propagation~\cite{wang2021patchmatchnet} produce the Stage~1 pixel-wise depth $Z_1^{\mathrm{pix}}$. These estimates initialize regional planes, which are subsequently refined through target-aligned decoupled plane-graph propagation. Reliability-guided selection then chooses between plane-derived depth $Z_1^\pi$ and pixel-wise depth $Z_1^{\mathrm{pix}}$, followed by image-guided refinement to obtain the full-resolution prediction.

Unless otherwise specified, image coordinates and camera intrinsics correspond to half-resolution Stage~1, and all 3D plane parameters are expressed in the reference camera coordinate system.

\subsection{Decoupled plane-graph propagation}
\label{sec:decoupled_propagation}
\label{sec:plane_initialization}
We construct triangular image regions $\{T_i\}$ offline using the IMGTR triangulation tool~\cite{hu2021imgtr,shewchuk1996triangle}. Triangles sharing an image-plane edge define the fixed neighborhood $\mathcal N(i)$, with at most three neighbors per region. Each node maintains an independent plane $\pi_i=(\bm n_i,d_i)$ with unit normal $\bm n_i$, satisfying $\bm n_i^{\mathsf T}\bm X+d_i=0$. The plane-induced camera-axis depth at pixel $p=(u,v)$ is~\cite{hartley2004multiple}
\begin{equation}
 \bm r(p)=K^{-1}(u,v,1)^{\mathsf T},\qquad
 Z_{\pi_i}(p)=-\frac{d_i}{\bm n_i^{\mathsf T}\bm r(p)}.
 \label{eq:render}
\end{equation}
where $K$ is the reference camera intrinsic matrix at Stage~1.

We form initial candidates by fitting planes to back-projected pixel depths~\cite{hoppe1992surface} with uniform or depth-variation weights, and include a fronto-parallel alternative. The regional multi-view matching cost determines the initial hypothesis. Each plane is assigned a confidence $W_i\in[0,1]$, initialized from pixel--plane agreement and regional priors and updated during propagation. Fitting and initialization details are given in Supplementary Secs.~A.4 and B.1.

As shown in \cref{fig:plane_graph_propagation}, our propagation jointly considers local geometric conditions and target-region matching evidence, aligns candidate depths along the target centroid ray, and independently aggregates depth and normals before residual refinement. The process runs for $L$ iterations within a message-passing framework~\cite{gilmer2017mpnn}. We describe one iteration and omit iteration superscripts.

\begin{figure*}[!t]
    \centering
    \includegraphics[width=\textwidth]{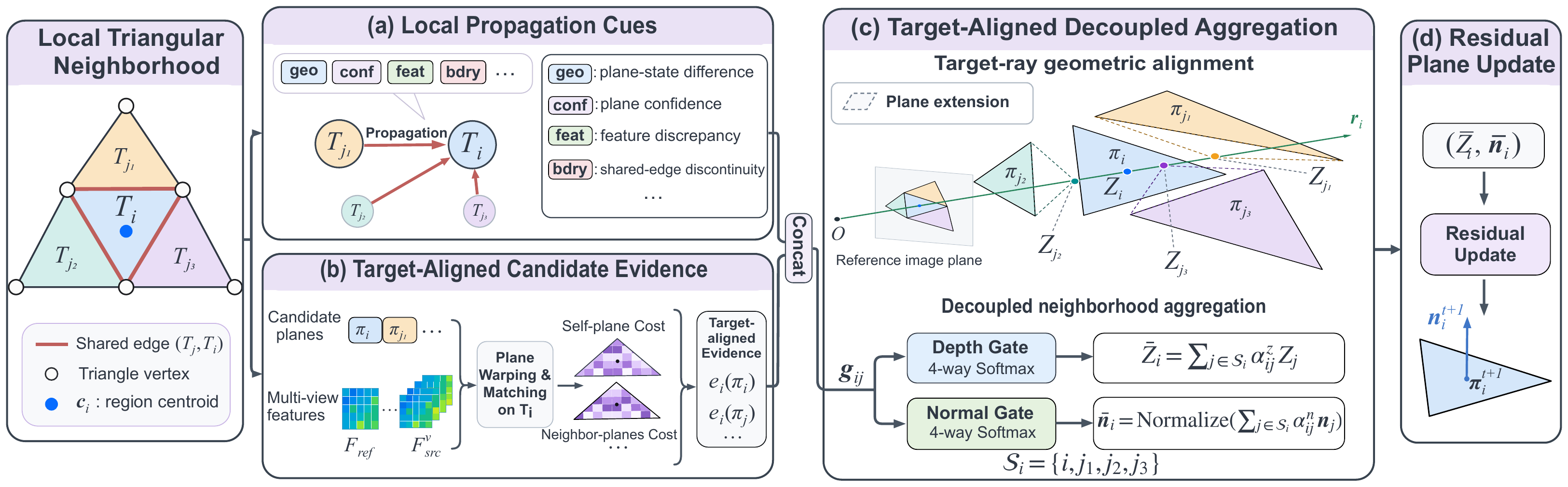}
    \caption{Target-aligned decoupled plane-graph propagation. (a) Local propagation cues on the triangular plane graph. (b) Candidate-plane matching costs evaluated over the target region. (c) Target-ray depth alignment and independently gated depth/normal aggregation. (d) Residual plane update. In (c), $Z_j$ denotes $Z_{j\rightarrow i}$.}
    \label{fig:plane_graph_propagation}
\end{figure*}

\subsubsection{Local cues and target-aligned evidence}
\label{sec:target_evidence}
For target region $T_i$, the candidate index set $\mathcal S_i=\{i\}\cup\mathcal N(i)$ indexes the target plane and its neighbors. As illustrated in \cref{fig:plane_graph_propagation}(a), pairwise propagation conditions include the normalized plane-state difference $\Delta\overline{\bm\pi}_{ij}$, feature discrepancy $d^F_{ij}$, predicted shared-edge discontinuity $q_{ij}$, and plane confidences $W_i,W_j$. Here, $\overline{\bm\pi}_i=[\bm n_i,d_i/Z_{\max}]$ and $\Delta\overline{\bm\pi}_{ij}=\overline{\bm\pi}_j-\overline{\bm\pi}_i$, where $Z_{\max}$ is the sample's upper depth bound. The feature discrepancy is the squared Euclidean distance between normalized centroid features. The discontinuity cue combines appearance and cross-edge geometry to condition propagation without imposing a hard boundary.

Since a neighboring plane may not explain the target region, we re-evaluate all candidates over the same $T_i$ using plane-induced homography warping and multi-view feature matching~\cite{zheng2014joint,zhang2020vismvsnet,gallup2007real,yao2018mvsnet,liu2022planemvs}, as shown in \cref{fig:plane_graph_propagation}(b). Matching costs and observation support are summarized by
\begin{equation}
 \bm e_i(\pi_j)=[E_1,E_2,E_3,E_4,E_5],
 \label{eq:multiview_evidence}
\end{equation}
where $E_1$ represents valid-view matching cost, $E_2$ measures cross-view cost variation, and $E_3$--$E_5$ describe valid projection coverage. We exclude out-of-bounds projections; valid projections are not necessarily unoccluded. Matching costs and evidence are detached before conditioning the propagation gates. These statistics are defined in Supplementary Sec.~A.7.

We encode the current plane state and regional matching cost $C_i$ as $\bm h_i=\phi([\overline{\bm\pi}_i,C_i])$ and construct the pairwise propagation condition as
\begin{equation}
 \bm g_{ij}=[\bm h_i,\bm h_j,\Delta\overline{\bm\pi}_{ij},q_{ij},d^F_{ij},W_i,W_j,\bm e_i(\pi_i),\bm e_i(\pi_j)].
 \label{eq:pair_condition}
\end{equation}
Here, $\phi$ is a shared node encoder, $C_i=\mathcal C_i(\pi_i)$ is the matching cost of the current plane on its own region, and brackets denote concatenation. This representation combines local relationships with target-specific observation support to condition subsequent propagation.

\subsubsection{Depth alignment and decoupled aggregation}
\label{sec:target_ray_aggregation}
To aggregate candidate depths consistently, we evaluate neighboring planes along the target centroid ray rather than transferring their depths at their original centroids. As shown in \cref{fig:plane_graph_propagation}(c), for the target centroid $\bm c_i$ and ray $\bm r_i=K^{-1}(\bm c_i^{\mathsf T},1)^{\mathsf T}$, the depth induced by plane $\pi_j$ is
\begin{equation}
 Z_{j\rightarrow i}=-\frac{d_j}{\bm n_j^{\mathsf T}\bm r_i},
 \qquad j\in\mathcal S_i.
 \label{eq:target_ray_depth}
\end{equation}
This evaluates candidate depths on the same target ray without modifying plane geometry. Invalid intersections are handled by numerical safeguards (Supplementary Sec.~A.8). Related geometric remapping strategies have been explored in~\cite{zhao2021confidence,wu2024gomvs}.

Since depth and orientation can exhibit different neighborhood relationships, we employ independent depth and normal propagation gates with attention-style normalization~\cite{velickovic2018gat}. For each branch $s\in\{z,n\}$, the self candidate and neighbors $j\in\mathcal N(i)$ are scored separately:
\begin{equation}
 \begin{aligned}
 l^s_{ii}&=G^s_{\mathrm{self}}([\bm h_i,\bm e_i(\pi_i)]),\quad
 l^s_{ij}=G^s_{\mathrm{nbr}}(\bm g_{ij}),\\
 \alpha^s_{ij}&=\frac{\exp(l^s_{ij}/\tau_g)}
 {\sum_{k\in\mathcal S_i}\exp(l^s_{ik}/\tau_g)},
 \quad j\in\mathcal S_i.
 \end{aligned}
 \label{eq:decoupled_weights}
\end{equation}
The four scoring MLPs have independent parameters, and $\tau_g$ is the normalization temperature. Depth and normals are then aggregated over $j\in\mathcal S_i$ using separate weights:
\begin{equation}
 \textstyle
 \bar Z_i=\sum_j\alpha^z_{ij}Z_{j\rightarrow i},\quad
 \bar{\bm n}_i=\Norm(\sum_j\alpha^n_{ij}\bm n_j).
 \label{eq:decoupled_aggregation}
\end{equation}
Here, $\Norm(\bm x)=\bm x/\max(\|\bm x\|_2,\epsilon)$. Including the self hypothesis allows the original plane to be retained when neighbor contributions are unreliable, while separate weights allow depth and orientation to draw on different neighborhood support.

Finally, two residual heads refine the aggregated depth and normal (\cref{fig:plane_graph_propagation}(d))~\cite{he2016resnet}. The depth correction $\delta Z_i$ acts along the target ray, while normal corrections $(\delta u_i,\delta v_i)$ are defined in the tangent basis $(\bm t_1,\bm t_2)$ of $\bar{\bm n}_i$. Using normalization-based retraction~\cite{absil2008optimization}, the updated plane is recovered as
\begin{equation}
 \begin{aligned}
 Z_i^+&=\operatorname{clip}(\bar Z_i+\delta Z_i,Z_{\mathrm{lo}},Z_{\max}),\\
 \bm n_i^+&=\Norm(\bar{\bm n}_i+\delta u_i\bm t_1+\delta v_i\bm t_2),\\
 d_i^+&=-Z_i^+(\bm n_i^+)^{\mathsf T}\bm r_i.
 \end{aligned}
 \label{eq:plane_recovery}
\end{equation}
Here, $Z_{\mathrm{lo}}$ is the allowed lower depth bound. The updated plane $\pi_i^+=(\bm n_i^+,d_i^+)$ is used in the next iteration, together with refreshed matching evidence, propagation conditions, and confidence.

\subsection{Reliability-guided selection and refinement}
\label{sec:reliability_fusion}
To prevent unreliable planar constraints from affecting complex regions, we selectively adopt the propagated planes according to their reliability. After $L$ iterations, bidirectional reprojection consistency checks~\cite{schoenberger2016mvs,xu2019acmm} compare the plane-derived geometry with source-view depth estimates from the shared pixel branch, without source-view plane propagation. The checks assess reprojection displacement and camera-axis depth discrepancies.

Combining learned confidence with geometric consistency~\cite{zhao2021confidence}, we define $R_i$ as the maximum regional pass rate across source views and adjust the final plane confidence by
\begin{equation}
 \widetilde W_i=W_i^{(L)}g(R_i),
 \label{eq:confidence_adjustment}
\end{equation}
where $g$ is a bounded, monotonic sigmoid-based mapping. This verification only adjusts the confidence used for plane adoption; it does not modify the estimated plane parameters.

The propagated planes are rendered as a Stage~1 depth map $Z_1^\pi$, and the adjusted confidence is broadcast to their associated pixels, with zero confidence assigned to uncovered regions. For $p\in T_i$, let $Z_1^\pi(p)=Z_{\pi_i^{(L)}}(p)$ and $\widetilde W_\pi(p)=\widetilde W_i$. The selected depth is
\begin{equation}
 Z_1^f(p)=
 \begin{cases}
 Z_1^\pi(p),&\widetilde W_\pi(p)\geq\tau_W,\\
 Z_1^{\mathrm{pix}}(p),&\text{otherwise},
 \end{cases}
 \label{eq:pixel_plane_selection}
\end{equation}
where $\tau_W$ controls plane adoption. The selected Stage~1 depth is finally upsampled and refined using PatchmatchNet's RGB-guided residual CNN~\cite{wang2021patchmatchnet}. The final hybrid normal map uses propagated plane normals where the full-resolution reliability mask selects planes, and normals derived from the refined depth elsewhere. Implementation details are provided in Supplementary Secs.~B--D.

\subsection{Training objectives}
\label{sec:training_objectives}
The training objective jointly supervises pixel depth, plane geometry, confidence, and boundary discontinuity:
\begin{equation}
 \begin{aligned}
 \mathcal L={}&\mathcal L_{\mathrm{pix}}
 +\lambda_p\mathcal L_{\mathrm{plane}}
 +\lambda_n\mathcal L_{\mathrm{normal}}\\
 &+\lambda_c\mathcal L_{\mathrm{conf}}
 +\lambda_e\mathcal L_{\mathrm{edge}}.
 \end{aligned}
 \label{eq:training_objective}
\end{equation}
The coefficients $\lambda_p,\lambda_n,\lambda_c,\lambda_e$ balance the supervision terms. The pixel loss follows PatchmatchNet's multi-scale and final-depth Smooth L1 supervision~\cite{wang2021patchmatchnet,girshick2015fastrcnn}. The plane loss applies confidence-weighted Smooth L1 supervision to rendered plane depths, with detached confidence weights. Within GT-derived planar regions, the normal loss uses the sign-invariant penalty $1-|\bm n_i^{\mathsf T}\bm n_i^{\mathrm{GT}}|$.

Following confidence-supervised MVS~\cite{kuhn2020deepcmvs,zhao2021confidence}, our confidence loss employs error-driven targets based on plane-depth errors, viewing-ray angle, and GT geometric priors. The edge loss uses weighted binary cross-entropy with GT discontinuity labels and a sparsity regularizer. Pixel depths and features are detached before entering the plane branch, and the final refinement loss does not back-propagate to plane geometry. Further loss definitions and training details are provided in Supplementary Secs.~E--F.

\begin{table*}[!tb]
\centering
\caption{Quantitative comparison on WHU-MVS. Acc@$\tau$ denotes the percentage of valid pixels with absolute depth error below $\tau$ meters. Planar metrics use a fixed GT-derived geometric planar region. Angular errors are reported as mean / median in degrees.}
\label{tab:whu_main}
\footnotesize
\setlength{\tabcolsep}{3pt}
\begin{tabular*}{\textwidth}{@{\extracolsep{\fill}}lccccc cccc@{}}
\toprule
 & \multicolumn{5}{c}{Global final depth} & \multicolumn{2}{c}{GT-planar: final output} & \multicolumn{2}{c}{GT-planar: half resolution}\\
\cmidrule(lr){2-6}\cmidrule(lr){7-8}\cmidrule(lr){9-10}
Method & MAE$\downarrow$ & RMSE$\downarrow$ & Acc@0.2$\uparrow$ & Acc@0.6$\uparrow$ & Acc@1.0$\uparrow$ & MAE$\downarrow$ & Normal$\downarrow$ & MAE$\downarrow$ & Normal$\downarrow$\\
 & (m) & (m) & (\%) & (\%) & (\%) & (m) & ($^\circ$) & (m) & ($^\circ$)\\
\midrule
PatchmatchNet & 0.2486 & 1.0522 & 76.08 & 95.41 & 97.50 & 0.1241 & 10.91 / 8.52 & 0.1359 & 8.49 / 6.54\\
CasMVSNet & 0.2580 & 1.4833 & \textbf{91.65} & \textbf{96.68} & 97.61 & 0.1177 & 9.49 / 7.15 & 0.1283 & 7.59 / 5.82\\
GeoMVSNet & 0.6916 & 2.6809 & 81.09 & 90.21 & 92.57 & 0.4130 & 13.72 / 8.87 & 0.4486 & 11.93 / 7.31\\
ET-MVSNet & 0.4930 & 2.3216 & 84.27 & 92.84 & 94.64 & 0.2024 & 11.85 / 7.66 & 0.2300 & 8.59 / 4.91\\
DiffMVS & 0.2202 & 0.9752 & 83.43 & 96.23 & 97.70 & 0.1038 & 6.62 / 4.88 & 0.1061 & 5.33 / 3.96\\
DPG-MVS & \textbf{0.2066} & \textbf{0.9527} & 81.13 & 96.23 & \textbf{97.98} & \textbf{0.0856} & \textbf{6.53} / \textbf{4.22}$^\dagger$ & \textbf{0.0785}$^\ddagger$ & \textbf{5.24} / \textbf{3.43} $^\ddagger$\\
\bottomrule
\end{tabular*}
\par\smallskip
\begin{minipage}{\textwidth}\footnotesize
$^\dagger$ Hybrid normals. $^\ddagger$ Propagated plane branch. See Sec.~\ref{sec:evaluation_protocol} for normal evaluation protocols.
\end{minipage}
\end{table*}

\begin{table}[!htb]
\centering
\caption{ENRICH-Aerial comparison on 72 test crops. Depth errors are in meters, accuracy in percent, and normal errors in degrees. Planar regions are GT-derived. All methods are evaluated on the same test crops using a common evaluation protocol.}
\label{tab:enrich_main}
\footnotesize
\renewcommand{\arraystretch}{1.05}
\setlength{\tabcolsep}{1pt}
\begin{tabular*}{\columnwidth}{@{\extracolsep{\fill}}lrrrrrr@{}}
\toprule
 & \multicolumn{4}{c}{Global final depth} & \multicolumn{2}{c}{GT-planar}\\
\cmidrule(lr){2-5}\cmidrule(lr){6-7}
Method & MAE$\downarrow$ & RMSE$\downarrow$ & \shortstack{Acc$\uparrow$\\@0.2m} & \shortstack{Acc$\uparrow$\\@0.5m} & MAE$\downarrow$ & \shortstack{Normal$\downarrow$\\Mean / med.}\\
\midrule
PatchmatchNet & 0.2499 & 2.1047 & 66.98 & 90.80 & 0.1501 & 24.49 / 21.67\\
CasMVSNet & 0.2389 & 2.2674 & \textbf{85.41} & \textbf{95.45} & 0.1483 & 18.70 / 15.82\\
GeoMVSNet & 1.3495 & 3.8623 & 25.41 & 43.38 & 1.3985 & 52.80 / 53.70\\
ET-MVSNet & 1.0603 & 3.7967 & 84.67 & 88.70 & 1.0901 & 24.02 / 22.62\\
DiffMVS & 0.2493 & 2.2530 & 80.79 & 92.96 & 0.1132 & 15.34 / 11.56\\
DPG-MVS & \textbf{0.2021} & \textbf{2.0724} & 77.53 & 94.13 & \textbf{0.1063} & \textbf{13.75 / 8.77}$^\dagger$\\
\bottomrule
\end{tabular*}
\par\smallskip
\begin{minipage}{\columnwidth}\footnotesize
$^\dagger$ Hybrid normals. See Sec.~\ref{sec:evaluation_protocol} for normal evaluation protocols.
\end{minipage}
\end{table}

\section{Experiments}
\subsection{Datasets and evaluation protocol}
\label{sec:evaluation_protocol}
\paragraph{WHU-MVS urban subset.}
We select urban scenes rich in buildings from the synthetic aerial dataset WHU-MVS~\cite{liu2020whumvs}. The training and test sets contain 28 and 9 scans, with 2,240 and 720 reference samples, respectively. All compared methods are evaluated on this urban subset using the same split. Scan lists and selection criteria: Supplementary Sec.~A.9.

\paragraph{ENRICH-Aerial nadir subset.}
We use the aerial nadir subset of the synthetic ENRICH dataset~\cite{marelli2023enrich}. The test set contains 72 crops of $1056\times704$ pixels, each with one reference view and four source views. Training and test sets are separated by flight strip and camera geometry before cropping. All compared methods use the same preprocessed test samples and depth search ranges. Preprocessing details: Supplementary Sec.~A.5.

\paragraph{Implementation details.}
PatchmatchNet and DPG-MVS are trained for the same number of epochs. The other methods are adapted and trained on our training split following their respective official training protocols. We use the same plane-adoption threshold for all triangular regions and examine its effect below. Training and inference settings, runtime, and peak GPU memory comparisons are provided in Supplementary Secs.~E.7 and H.

Planar evaluation regions are defined from GT geometry and fixed across methods; they are distinct from predicted plane-adoption regions (Supplementary Sec.~G.9).

\phantomsection
\label{par:normal_protocol}
\paragraph{Normal evaluation.}
We report analytical plane normals at Stage~1 ($^\ddagger$) and reliability-selected hybrid normals at the final output ($^\dagger$). Baseline normals and normals for all Stage~1 outputs in \cref{tab:geometric_evolution} are derived from their respective predicted depths. GT reference normals are computed from GT depth at the corresponding scale. Matched-protocol comparisons are provided in Supplementary Sec.~G.7.

\subsection{Comparison with existing methods}

\paragraph{WHU-MVS comparison.}
In \cref{tab:whu_main}, our full-image MAE and RMSE are $0.2066\,\mathrm{m}$ and $0.9527\,\mathrm{m}$, respectively, both the lowest among the compared methods. Full-image MAE is reduced by $16.9\%$ relative to PatchmatchNet and $6.2\%$ relative to DiffMVS. Planar-region MAE is $0.0856\,\mathrm{m}$, a $31.0\%$ reduction relative to PatchmatchNet.

The propagated S1 branch achieves a planar-region MAE of $0.0785\,\mathrm{m}$, showing that improvements are already present before final refinement. CasMVSNet retains higher accuracy at tighter error thresholds.

\paragraph{ENRICH-Aerial comparison.}
In \cref{tab:enrich_main}, DPG-MVS achieves the lowest full-image MAE ($0.2021\,\mathrm{m}$) and RMSE. Its planar-region MAE ($0.1063\,\mathrm{m}$) is $6.1\%$ lower than that of DiffMVS. CasMVSNet retains higher thresholded accuracy. Regional error distributions for ET-MVSNet and GeoMVSNet: Supplementary Sec.~G.5.

\subsection{Plane evolution and selection}

\begin{table}[!t]
\centering
\caption{Stage 1 outputs of the same DPG-MVS model on WHU-MVS. MAE is in meters; normals are derived from each depth output and evaluated in degrees (mean / median).}
\label{tab:geometric_evolution}
\footnotesize
\renewcommand{\arraystretch}{1.10}
\setlength{\tabcolsep}{2pt}
\begin{tabular*}{\columnwidth}{@{\extracolsep{\fill}}lcccc@{}}
\toprule
 & \multicolumn{3}{c}{Depth MAE$\downarrow$} & \shortstack{Depth-derived\\normal$\downarrow$}\\
\cmidrule(lr){2-4}
Output & Global & Planar & Non-planar & Mean / median\\
\midrule
S1 pixel & 0.2727 & 0.1279 & 0.3584 & 8.10 / 6.69\\
S1 initial plane & 1.1833 & 0.2953 & 1.6859 & 9.94 / 4.54\\
S1 GNN plane & 0.9076 & \textbf{0.0785} & 1.3837 & 5.80 / \textbf{3.79}\\
S1 fusion & \textbf{0.2558} & 0.0951 & \textbf{0.3511} & \textbf{5.57} / 3.91\\
\bottomrule
\end{tabular*}
\end{table}

\begin{figure}[!t]
\centering
 \includegraphics[width=\columnwidth]{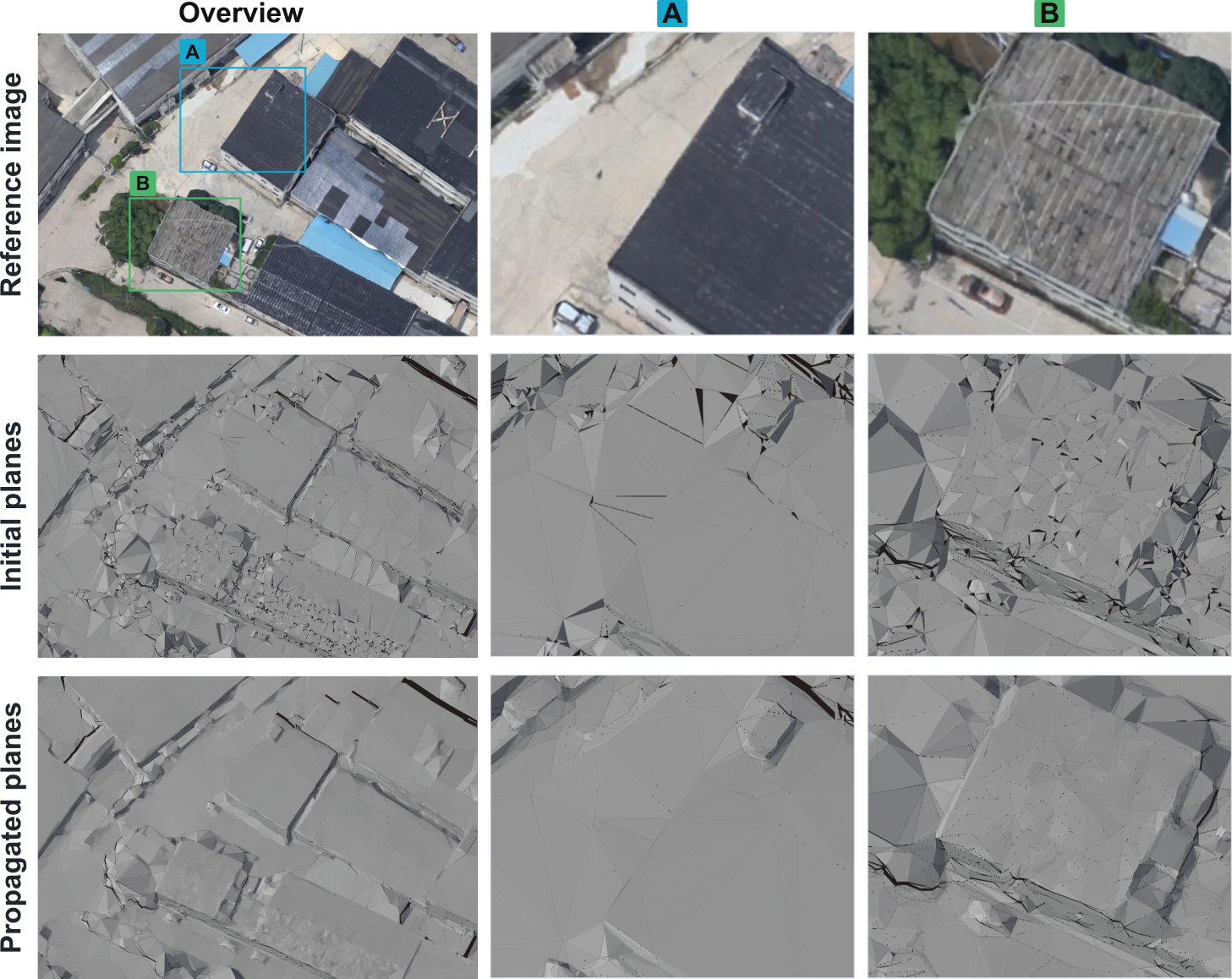}
 \caption{Stage~1 plane evolution. Rows show reference RGB, initial planes, and propagated planes. Close-ups A and B correspond to the cyan and green boxes in the overview. The renderings show plane hypotheses before pixel--plane selection and final refinement.}
 \label{fig:plane_evolution_clay}
\par\medskip
\centering
 \includegraphics[width=\columnwidth]{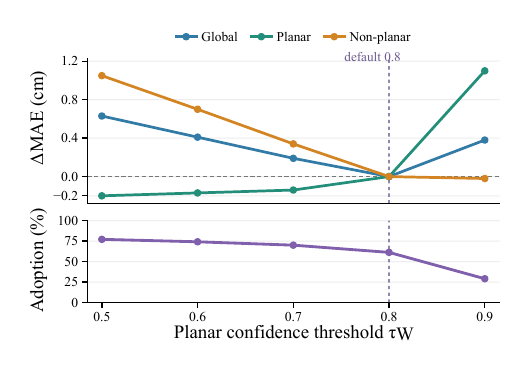}
 \caption{Sensitivity to the plane-adoption threshold on WHU-MVS with fixed model weights. Top: changes in final Stage~0 MAE (cm) relative to $\tau_W=0.8$; negative values indicate lower error. Bottom: percentage of valid reference pixels assigned plane-derived depth.}
 \label{fig:threshold_sensitivity}
\end{figure}

\Cref{tab:geometric_evolution} compares pixel-wise depth, initial planes, propagated planes, and selected depth at the same Stage~1 resolution. Plane propagation reduces planar-region MAE from $0.2953$ to $0.0785\,\mathrm{m}$ and mean depth-derived normal error from $9.94^\circ$ to $5.80^\circ$. \Cref{fig:plane_evolution_clay} also shows more coherent roof geometry and reduced orientation variation under the fixed triangular topology, although some boundary artifacts remain.

Despite these improvements, propagated plane-only depth remains less accurate than pixel-wise depth in non-planar regions ($1.3837$ versus $0.3584\,\mathrm{m}$), motivating selective adoption of planar estimates. Reliability-guided selection reduces planar-region MAE from the pixel-wise baseline of $0.1279$ to $0.0951\,\mathrm{m}$, while maintaining non-planar depth accuracy at $0.3511\,\mathrm{m}$. Together with the pixel--plane complementarity visualization in \cref{fig:normal_fusion_process}, these results illustrate the complementary roles of the two representations: regional planes improve accuracy on planar surfaces, while retaining pixel-wise estimates helps preserve accuracy in complex regions. Supplementary Sec.~G.4 provides same-scale comparison details. At Stage~1, geometric verification switches plane adoption to pixel estimates in $3.61\%$ of valid triangle-covered pixels, reducing MAE within these regions by $16.32\%$ (Supplementary Sec.~G.3).

\Cref{fig:threshold_sensitivity} illustrates the trade-off between planar and non-planar depth accuracy. Among the five tested thresholds, $0.8$ yields the lowest full-image MAE with fixed model weights. Lower thresholds slightly reduce planar-region MAE but increase non-planar and full-image MAE. Raising the threshold to $0.9$ reduces plane adoption from $61.2\%$ to $29.1\%$ and increases full-image MAE by approximately $1.8\%$.

\subsection{Analysis of plane-graph propagation}

\begin{table}[!t]
\centering
\caption{Component and supervision ablations on WHU-MVS. S0 reports final-depth MAE; S1 reports plane-branch MAE and analytical plane-normal errors$^\ddagger$ on fixed GT-derived planar regions. Errors are in meters and degrees (mean / median), respectively.}
\label{tab:structural_ablation}
\footnotesize
\renewcommand{\arraystretch}{1.10}
\setlength{\tabcolsep}{2pt}
\begin{tabular*}{\columnwidth}{@{\extracolsep{\fill}}lccc@{}}
\toprule
Variant & \shortstack{S0 global\\MAE$\downarrow$} & \shortstack{S1 planar\\MAE$\downarrow$} & \shortstack{S1 normal$^\ddagger\downarrow$\\Mean / med.}\\
\midrule
  PatchmatchNet & 0.2486 & 0.1359 & --\\
  Local-only & 0.2243 & 0.2889 & 6.79 / 3.78\\
  Shared propagation & 0.2163 & 0.0959 & 5.33 / \textbf{3.43}\\
  Centroid transfer & 0.2173 & 0.1051 & 6.52 / 3.86\\
  w/o 5D evidence & 0.2155 & 0.1005 & 5.46 / 3.60\\
  w/o edge prediction & 0.2153 & 0.0876 & 5.45 / 3.57\\
  w/o normal supervision & 0.2133 & 0.0887 & 5.87 / 3.54\\
  w/o residual updates & 0.2138 & 0.0867 & 5.39 / 3.54\\
  DPG-MVS & \textbf{0.2066} & \textbf{0.0785} & \textbf{5.24 / 3.43}\\
\bottomrule
\end{tabular*}
\par\smallskip
\raggedright\footnotesize
PatchmatchNet uses S1 pixel depth and has no analytical plane normals. Centroid transfer uses fixed weights; other ablation variants are retrained.
\end{table}

\begin{figure}[!t]
    \centering
    \includegraphics[width=\columnwidth]{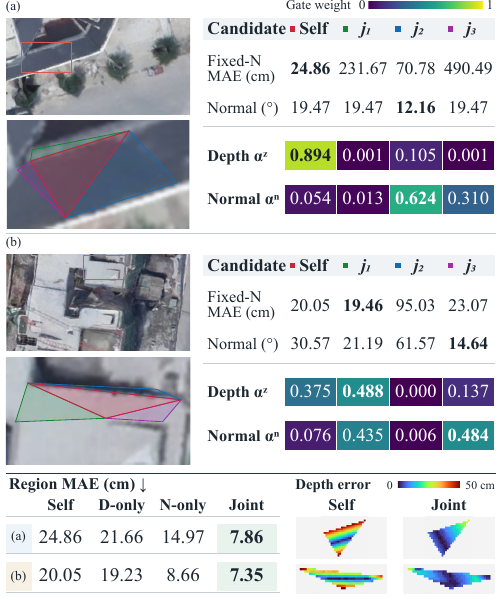}

    \caption{Case analysis of decoupled plane-graph propagation. Candidate errors and learned gate weights are shown for two target regions. Fixed-N MAE measures regional depth error using each candidate's target-ray depth while keeping the target's pre-aggregation normal fixed. The bottom table compares regional depth MAE under four aggregation settings before residual updates.}
    \label{fig:decoupled_case_analysis}
\end{figure}

We conduct component ablations on WHU-MVS to examine neighborhood propagation, independent depth and normal aggregation, and target-ray alignment (\cref{tab:structural_ablation}). All variants are evaluated on the same 720 samples and fixed GT-derived planar regions. Centroid transfer is an inference-time substitution with fixed weights; the other ablation variants are retrained. All DPG-MVS variants retain pixel--plane selection and final refinement.

\paragraph{Neighborhood propagation and decoupled aggregation.}
Local-only achieves a Stage~1 planar MAE of $0.2889\,\mathrm{m}$, whereas Shared propagation reduces it to $0.0959\,\mathrm{m}$, showing the benefit of incorporating neighboring plane hypotheses beyond local updates. Independent depth and normal aggregation further reduces planar MAE to $0.0785\,\mathrm{m}$, an $18.1\%$ reduction relative to Shared propagation. Mean analytical normal error decreases slightly from $5.33^\circ$ to $5.24^\circ$, while the median remains $3.43^\circ$. Thus, the main gain from decoupling is improved plane-depth localization while maintaining orientation accuracy.

\paragraph{Decoupled aggregation behavior.}
\Cref{fig:decoupled_case_analysis} illustrates distinct gate preferences: in (a), the depth gate favors Self while the normal gate favors $j_2$; in (b), the two gates favor $j_1$ and $j_3$, respectively. On the WHU-MVS test set, the proportion of regions with different top-weighted depth and normal candidates increases from $58.4\%$ in the first propagation iteration to $75.5\%$ in the final iteration. The mean total variation (TV) distance between the two gate-weight distributions also rises from $0.408$ to $0.440$. At fixed candidate states from the same trained model, we use the depth weights in both branches (Shared-Z), or the normal weights in both branches (Shared-N). On fixed GT-derived planar regions, decoupled aggregation achieves a pixel-weighted depth MAE of $7.51\,\mathrm{cm}$, compared with $7.93\,\mathrm{cm}$ and $8.11\,\mathrm{cm}$, respectively, before residual updates. These results support the benefit of independent aggregation for planar geometry (Supplementary Sec.~G.8).

\begin{figure*}[!t]
 \centering
 \includegraphics[width=\textwidth]{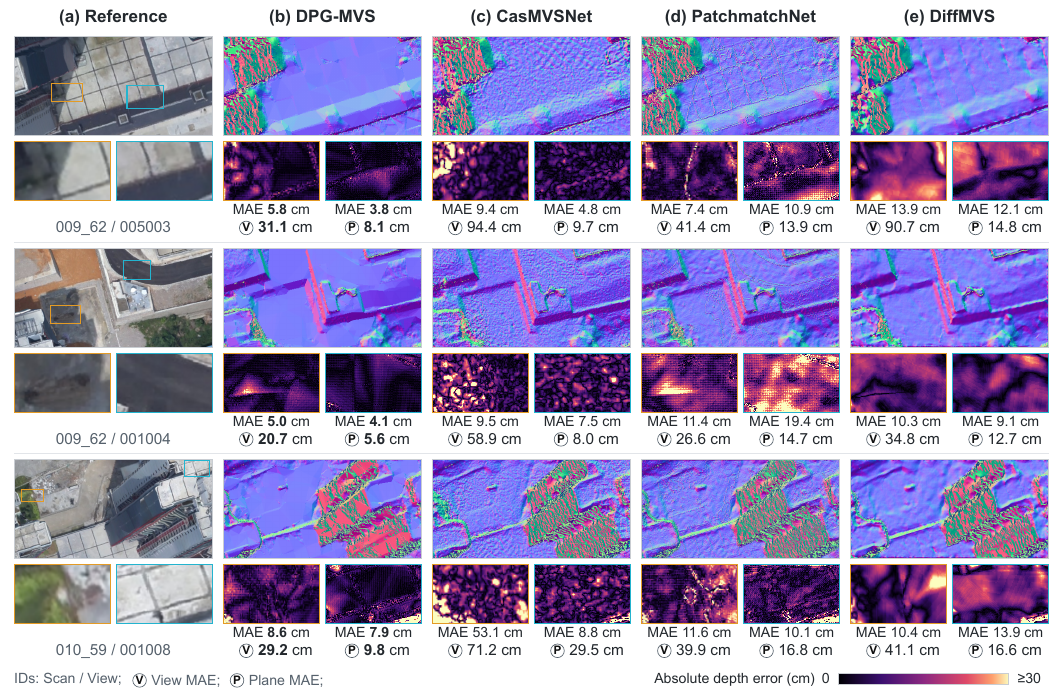}
 \caption{\textbf{Surface normals and depth errors on WHU-MVS.} Columns show reference RGB, DPG-MVS, CasMVSNet, PatchmatchNet, and DiffMVS. Orange and cyan boxes identify matched RGB crops and absolute depth-error maps; crop MAEs are shown below. V and P denote full-view and fixed GT-planar-region MAE, respectively. Errors are in centimeters. Error maps saturate at 30 cm; reported MAEs use unclipped errors. DPG-MVS uses hybrid normals; see Sec.~\ref{sec:evaluation_protocol}.}
 \label{fig:whu_qualitative_comparison}
\end{figure*}

\paragraph{Centroid transfer vs. ray intersection.}
Neighboring plane depths at their own region centroids correspond to different camera rays and therefore lack a common spatial reference. With the trained model weights fixed, Centroid transfer replaces centroid-ray intersection with each neighbor's own-centroid depth (Supplementary Sec.~G.6). Planar MAE increases from $0.0785$ to $0.1051\,\mathrm{m}$, and mean analytical normal error rises from $5.24^\circ$ to $6.52^\circ$. This fixed-weight intervention supports the importance of aligning candidate depths on the target centroid ray before aggregation.

\paragraph{Auxiliary evidence and supervision.}
Removing 5D matching evidence increases planar MAE to $0.1005\,\mathrm{m}$, while removing normal supervision raises mean analytical normal error from $5.24^\circ$ to $5.87^\circ$. Removing edge prediction or residual plane updates also degrades the results (\cref{tab:structural_ablation}). These ablations support the contributions of observation evidence, boundary cues, geometric supervision, and residual updates to plane propagation.

\subsection{Qualitative results and limitations}

\Cref{fig:whu_qualitative_comparison} compares surface normals and local depth errors across three urban views. DPG-MVS produces coherent normals over large rooftops and distinct orientation changes across adjoining roof surfaces. The matched crops show lower local depth errors than the compared baselines, including in the vegetation-containing region. These observations complement the test-set results in \cref{tab:whu_main} and are consistent with the pixel--plane complementarity examined in \cref{tab:geometric_evolution}.

A single plane may poorly approximate a fixed 2D region spanning eaves, facades, or vegetation. Reliability-guided pixel--plane selection retains pixel-wise depth when plane confidence is insufficient; the accuracy of the retained depth therefore depends on the pixel estimates. Final RGB-guided residual refinement does not enforce coplanarity within a region.

\section{Conclusion}
We presented DPG-MVS, an aerial MVS framework combining target-aligned decoupled plane-graph propagation with reliability-guided pixel--plane selection. Evaluating candidate planes over a common target region and aligning their depths through centroid-ray intersection enables independent aggregation of depth and orientation. Experiments on WHU-MVS and ENRICH-Aerial demonstrate improved full-image and planar-region depth accuracy. Controlled analyses show that plane propagation improves regional geometry, while reliability-guided selection retains planar-depth benefits and maintains comparable accuracy in non-planar regions.

Future work will explore adaptive triangulation and more flexible regional surface representations to better handle geometric boundaries and curved surfaces.

\clearpage
\section*{LLM Usage Statement}
The core research design, code development, experimental verification, and result analysis of this study were all independently completed by the authors. Only during the final drafting stage, the English expression of the paper was corrected for grammar and optimized for sentence fluency using a designated LLM tool. No changes were made to any core academic viewpoints, experimental data, or method descriptions.

\clearpage
\setcounter{section}{0}
\renewcommand{\theHsection}{supp.\arabic{section}}
\renewcommand{\theHsubsection}{supp.\arabic{section}.\arabic{subsection}}
\renewcommand{\theHequation}{supp.\arabic{equation}}
\renewcommand{\theHfigure}{supp.\arabic{figure}}
\renewcommand{\theHtable}{supp.\arabic{table}}
\setlength{\headheight}{12pt}
\setcounter{equation}{0}
\setcounter{table}{0}
\setcounter{figure}{0}
\renewcommand{\thesection}{\Alph{section}}
\renewcommand{\thesubsection}{\thesection.\arabic{subsection}}
\renewcommand{\theequation}{S\arabic{equation}}
\renewcommand{\thetable}{S\arabic{table}}
\renewcommand{\thefigure}{S\arabic{figure}}
\setcounter{tocdepth}{1}
\pagestyle{fancy}
\fancyhf{}
\fancyhead[C]{\small\color{black!75}DPG-MVS --- Supplementary Material}
\fancyfoot[C]{\thepage}
\renewcommand{\headrulewidth}{0.3pt}

\twocolumn[{%
  \centering
  {\Large\bfseries DPG-MVS: Decoupled Plane-Graph Propagation\par}
  {\Large\bfseries for Aerial Multi-View Stereo\par}
  \vspace{0.45em}
  {\large Supplementary Material\par}
  \vspace{0.9em}
}]
\thispagestyle{plain}
{\small\tableofcontents}
\medskip
This supplement provides implementation, training, and evaluation details omitted from the main paper.
\section{Notation and implementation settings}
\label{supp:settings}
\subsection{Coordinate and scale conventions}
Let $T_i$ denote an image triangle and $\pi_i=(\bm n_i,d_i)$ its plane, $\bm n_i^{\mathsf T}\bm X+d_i=0$, in the reference camera frame. Geometry before final refinement uses half-resolution Stage~1 coordinates and camera-axis depth $Z$ in meters. For $\overline p=(u,v,1)^{\mathsf T}$, use $\bm r(p)=K_r^{-1}\overline p$ for back-projection and its unit vector $\widehat{\bm r}(p)$ for angular terms. The triangulation specifies 2D topology, not GT plane labels; $C_i$ is regional matching cost and $\bm e_i$ is five-dimensional candidate evidence.

\subsection{Progress and gate-temperature schedule}
Training progress $a\in[0,1]$ is the ratio of completed optimization steps to the total number of steps; out-of-range inputs are clipped to this interval. The gate temperature is annealed independently according to a cosine schedule, with its final value fixed for validation and standalone inference:
\begin{equation}
 \tau_g(a)=0.55+0.45\frac{1+\cos(\pi a)}{2}.
\end{equation}

\subsection{Propagation and selection parameters}
\begin{table}[!htbp]
 \centering
 \small
 \caption{Hyperparameters for plane propagation and reliability-guided selection.}
 \label{tab:hyperparameters}
 \footnotesize
 \setlength{\tabcolsep}{4pt}
 \renewcommand{\arraystretch}{1.08}
 \begin{tabular}{@{}p{0.18\columnwidth}p{0.51\columnwidth}p{0.23\columnwidth}@{}}
 \toprule
 Parameter & Meaning & Value\\
 \midrule
 $L$ & Propagation iterations & $3$\\
 $\tau_g$ & Gate temperature & $1.0\rightarrow0.55$\\
 $\rho_z$ & Depth residual bound & $0.05Z_{\max}$\\
 $\rho_n$ & Tangent residual bound & $0.15$\\
 $\rho_W$ & Confidence update bound & $0.3$\\
 $N_{\mathrm{self}}$ & Self-candidate cutoff (pixels) & $4$\\
 $\kappa_{\min}$ & Compensation lower bound & $0.15$\\
 $g_{\min}$ & Verification factor floor & $0.25$\\
 $\tau_R$ & Support transition center & $0.40$\\
 $T_R$ & Support transition temperature & $0.04$\\
 $\tau_W$ & Plane-adoption threshold & $0.80$\\
 \bottomrule
 \end{tabular}
\end{table}

All regions share $\tau_W$. Geometric-check tolerances $\delta_p$ (Stage~1 pixels) and $\delta_z$ (meters) are dataset-specific.

\subsection{Depth-based plane initialization}
\label{supp:initialization}
From the back-projected Stage~1 pixel predictions, we fit two orthogonal least-squares planes per triangle: one uniform and one weighted to downweight local depth discontinuities. A fronto-parallel plane through the mean point serves as the third candidate and as the fallback for degenerate fits. The candidate with the lowest regional plane-induced multi-view matching cost initializes propagation.

\subsection{ENRICH-Aerial preprocessing and camera updates}
\label{supp:preprocessing}
We use nadir imagery from the aerial subset of ENRICH~\cite{suppbib:marelli2023enrich}. Images of $6016\times4016$ are scaled by approximately $0.6$, then cropped to $1056\times704$ from one vertically centered row. Horizontal stride is 528 pixels, with the last window aligned to the right edge. Each sample has one reference and four adjacent source views from the same flight strip. Train/test strips are separated by camera-geometry checks before cropping; all methods share the resulting split and test crops.

We resize RGB by area interpolation and GT depth by nearest neighbor. Camera intrinsics follow the per-view image transform $(u,v)\mapsto(s_xu-t_x,s_yv-t_y)$, where $(t_x,t_y)$ is the crop origin after resizing. Extrinsics and metric depth are unchanged. Offline test-sample construction uses reference GT depth to locate corresponding crop centers across views and valid GT depth quantiles to set the depth-search bounds. Coverage checks use the fields of view. All compared methods receive the same crops, cameras, and search bounds and are evaluated with the same masks and metrics.

\subsection{Offline triangulation and graph interfaces}
\label{supp:triangulation}
IMGTR~\cite{suppbib:hu2021imgtr} computes a constrained Delaunay triangulation offline on the cropped reference RGB. We store vertices, triangle indices, shared-edge adjacency, and triangle-to-pixel indices in crop coordinates. This 2D graph is fixed; predicted depths initialize 3D planes and the GNN updates them. GT-derived planar labels serve supervision and evaluation only.

\subsection{Target-region warping and multi-view evidence}
\label{supp:evidence_statistics}
Each candidate in $\mathcal S_i=\{i\}\cup\mathcal N(i)$ is scored over the same target pixels $p\in T_i$. We bilinearly sample source features using plane-induced homographies~\cite{suppbib:liu2022planemvs}. With relative pose $\bm X_v=R_{vr}\bm X_r+\bm t_{vr}$ and intrinsics $K_r,K_v$, the target-to-source homography is
\[
 H_v(\pi_j)=K_v\left(R_{vr}-\frac{\bm t_{vr}\bm n_j^{\mathsf T}}{d_j}\right)K_r^{-1}.
\]

Let $c_v(p;\pi)=[1-\operatorname{sim}_v(p;\pi)]/2$, where $\operatorname{sim}_v$ is the mean cosine similarity across channel groups~\cite{suppbib:guo2019gwc}. The in-FOV mask $m_v(p;\pi)$ equals one when the homogeneous projection denominator exceeds $\epsilon$ and the projected coordinate lies within the source feature map. This mask measures sampling coverage. We aggregate valid-view costs with the pixel branch's view weights $\omega_v(p)$:
\begin{equation}
 C_p(\pi)=\frac{\sum_{v=1}^{V}\omega_v(p)m_v(p;\pi)c_v(p;\pi)}{\sum_{v=1}^{V}\omega_v(p)m_v(p;\pi)+\epsilon}.
 \label{supp:eq:valid_view_cost}
\end{equation}
Let $N_p=\sum_vm_v(p;\pi)$ denote the number of valid source views for each pixel, and $A_k=\{p\in T_i:N_p\geq k\}$. Once the candidate and target region are fixed, their arguments are omitted. For pixels valid in at least two views, disagreement is measured by the unweighted standard deviation $s_p$ of valid-view costs. The five-dimensional evidence is
\begin{equation}
 \begin{aligned}
 \bm e_i(\pi)&=[E_1,E_2,E_3,E_4,E_5],\\
 E_1&=\langle C_p\rangle_{A_1},\quad E_2=\langle s_p\rangle_{A_2},\quad
 E_3=\frac{\sum_{p\in T_i}N_p}{V|T_i|},\\
 E_4&=\frac{|A_1|}{|T_i|},\qquad E_5=\frac{|A_2|}{|T_i|}.
 \end{aligned}
 \label{supp:eq:multiview_evidence}
\end{equation}
Here $\langle\cdot\rangle_{A_k}$ denotes the mean over $A_k$. Set $E_1=0.5$ when $A_1$ is empty and $E_2=0$ when $A_2$ is empty. The coverage entries $E_3$--$E_5$ give both gates the observation support for each candidate's cost and disagreement estimates.

\subsection{Local cues and propagation safeguards}
\label{supp:local_cues}
For the target-ray intersection in main-paper Eq.~(4), we replace a neighbor's candidate depth with the target's centroid depth $Z_i$ if the intersection depth is at most $0.01\,\mathrm m$, exceeds $Z_{\max}$, or satisfies $\lvert\bm n_j^{\mathsf T}\bm r_i\rvert<10^{-3}$. The fallback changes only the depth value used in aggregation; the gate weights and normal candidates are retained. Triangles with fewer than $N_{\mathrm{self}}$ pixels retain their graph nodes but have their self-candidate logits suppressed. Plane-dependent cues from main-paper Sec.~3.2.1 are recomputed at each propagation iteration.

\subsection{WHU-MVS urban subset and scan lists}
\label{supp:whu_split}
All methods use this building-rich subset of the official WHU-MVS release. Each scan contributes 80 reference samples, for 2,240 training and 720 test samples.

\noindent\begin{tabular}{@{}lp{0.75\columnwidth}@{}}
\toprule
Split & Scan IDs\\
\midrule
Train (28) & 007\_74, 007\_77, 007\_80, 007\_92, 007\_95, 007\_98\\
 & 008\_74, 008\_77, 008\_80, 008\_92, 008\_95, 008\_98\\
 & 009\_77, 009\_80, 009\_92, 009\_98\\
 & 010\_92, 010\_95, 010\_98, 010\_101\\
 & 011\_92, 011\_95, 011\_98, 011\_101\\
 & 012\_92, 012\_95, 012\_98, 012\_101\\
\midrule
Test (9) & 009\_53, 009\_56, 009\_59, 009\_62\\
 & 010\_56, 010\_59, 010\_62\\
 & 012\_35, 012\_38\\
\bottomrule
\end{tabular}

\section{Iterative plane-confidence updates}
\label{supp:confidence}
\subsection{Confidence initialization and update}
Learned confidence $W_i$ estimates the reliability of plane $\pi_i$. Its initial value combines pixel--plane depth agreement, regional feature variation, and the smallest-to-total covariance eigenvalue ratio in an exponentially decaying prior computed from predictions. A 16D image descriptor pools normalized centroid and edge-midpoint features. At iteration $\ell$,
\begin{equation}
 W_i^{(\ell+1)}=\operatorname{clip}\!\left(W_i^{(\ell)}+\rho_W\tanh U(\bm z_i^{(\ell)}),0,1\right).
 \label{eq:confidence_update}
\end{equation}
Here $\rho_W=0.3$ (numerical floor $10^{-6}$); $\bm z_i^{(\ell)}$ includes node state, current and changed matching cost, confidence and its prior, fitting statistics, and the image descriptor. Gate inputs receive detached confidence. Training targets and gradient paths appear in Secs.~\ref{supp:confidence_loss} and~\ref{supp:gradients}.

\section{Geometric verification and pixel--plane selection}
\label{supp:verification}
After bidirectional reprojection using predicted source-view depths, let $\varepsilon_v^p$ be the Euclidean pixel displacement and $\varepsilon_v^z$ the absolute camera-axis depth difference from the reference plane depth. Set $b_v(p)=1$ for positive reference plane depth and positive bilinearly sampled source depth (zero padding). A valid pair passes ($\chi_v(p)=1$) if both
\begin{equation}
 \varepsilon_v^p<\delta_p/\kappa_i,\qquad \varepsilon_v^z<\delta_z/\kappa_i,
 \label{eq:crosscheck_thresholds}
\end{equation}
where $\kappa_i=\max(|n_{i,z}|,\kappa_{\min})$. The regional support and confidence mapping are
\begin{equation}
 \begin{split}
 R_i&=\max_v\frac{\sum_{p\in T_i}\chi_v(p)}
                       {\sum_{p\in T_i}b_v(p)+\epsilon},\\
 g(R)&=g_{\min}+(1-g_{\min})\sigma\!\left(\frac{R-\tau_R}{T_R}\right).
 \end{split}
 \label{eq:crosscheck_support}
\end{equation}
A view with no valid pairs contributes zero. Verification is skipped if source depths are absent. We apply $g(R_i)$ and select pixel or plane depth using main-paper Eqs.~(8) and~(9). Sec.~\ref{supp:grouped_reports} reports the effect of verification.

\begin{figure}[!t]
 \centering
 \small
 \includegraphics[width=\columnwidth]{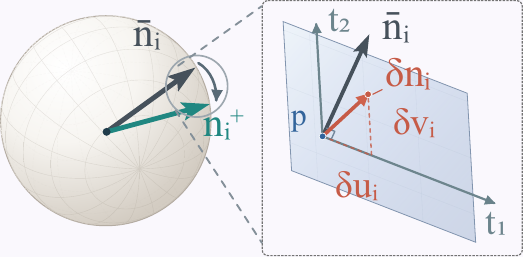}
 \caption{Tangent-space correction of the propagated plane normal.}
 \label{supp:fig:tangent_residual}
\end{figure}

\section{Residual plane updates}
\label{supp:residual}
The independent depth and normal residual heads $H_z,H_n$ share the input
\begin{equation}
 \bm x_i=[\psi([\bar{\bm n}_i,\bar Z_i/Z_{\max}]),\bm h_i,C_i,\bm F_i].
\end{equation}
The encoder $\psi$ and both heads are MLPs of hidden width 64. The heads produce
\begin{equation}
 \delta Z_i=\rho_z\tanh H_z(\bm x_i),\quad
 (\delta u_i,\delta v_i)=\rho_n\tanh H_n(\bm x_i),
 \label{eq:bounded_residuals}
\end{equation}
where $\rho_z=0.05Z_{\max}$ and $\rho_n=0.15$ bounds each tangent component.
Choose camera axis $\bm c=\bm e_x$, or $\bm e_y$ when $|\bar n_{i,x}|>0.9$, and form
\[
 \bm t_1=\Norm(\bar{\bm n}_i\times\bm c),\quad
 \bm t_2=\Norm(\bar{\bm n}_i\times\bm t_1).
\]
\Cref{supp:fig:tangent_residual} illustrates the tangent-space correction used in main-paper Eq.~(7). The final RGB-guided refinement follows PatchmatchNet~\cite{suppbib:wang2021patchmatchnet}.

\section{Training objectives and supervision}
\label{supp:losses}
This section expands the five training objectives in the main paper. Let $\ell_{\rm SL1}$ denote elementwise Smooth L1~\cite{suppbib:girshick2015fastrcnn} and $\operatorname{sg}$ stop-gradient. All depth supervision is applied only to valid GT; empty supervision sets return zero loss. GT-derived regional labels are used for training and fixed-region evaluation, not as inference inputs.

\subsection{Pixel and final-output depth supervision}
We sum the mean Smooth L1 losses on valid GT pixels at the corresponding scales for all Stage~3 and Stage~2 iterations, the original Stage~1 pixel estimate, and the final Stage~0 depth. The Stage~1 plane estimate uses the separate loss below.

\subsection{Confidence-weighted plane depth}
For the broadcast verified confidence $\widetilde W(p)$, define
\[
 x_p=\operatorname{clip}\!\left(\frac{\operatorname{sg}(\widetilde W(p))-\eta_l}{\eta_h-\eta_l},0,1\right),
\]
\[
 w_p=\gamma(3x_p^2-2x_p^3),\quad
 r_\pi(p)=\ell_{\rm SL1}(Z_\pi(p)-Z_1^{\rm GT}(p)).
\]
On the valid Stage~1 GT pixels $\mathcal M_1$, the weighted loss is
\begin{equation}
 \mathcal L_{\rm plane}=\frac{\sum_{p\in\mathcal M_1}w_pr_\pi(p)}{\sum_{p\in\mathcal M_1}w_p+\epsilon}.
\end{equation}
We use $(\eta_l,\eta_h,\gamma)=(0.2,0.8,1.5)$ and return zero loss if the sum of valid weights is too small. The stop-gradient in $x_p$ prevents updates to the confidence through the weights.

\subsection{Analytical plane-normal supervision}
We apply the sign-invariant normal penalty from main-paper Sec.~3.4 to unit normals, using GT-fitted planes as targets. We sum the penalties with weights $\nu_i$ and divide by $\sum_i\nu_i+\epsilon$. Hard-label mode uses the GT-derived planar label, while soft mode uses offline supervision weights. Patches with fewer than three pixels are excluded.

\subsection{Dynamic confidence target and geometric auxiliary loss}
\label{supp:confidence_loss}
For valid pixels outside triangle boundaries, we define
\[
 e_p=|Z_{\pi}(p)-Z_1^{\rm GT}(p)|\,c_p,\quad
 c_p=\operatorname{clip}\!\left(|\bm n_i^{\mathsf T}\widehat{\bm r}(p)|,0.1,1\right).
\]
\begin{equation}
 \overline E_i=\frac{\sum_{p\in\mathcal M_i^{\rm conf}}e_p}{|\mathcal M_i^{\rm conf}|+\epsilon},\quad
 W_i^\star=\left[1+(\overline E_i/\sigma_c)^2\right]^{-1}.
\end{equation}
Here, $\widehat{\bm r}$ is the unit viewing ray, and $\mathcal M_i^{\rm conf}$ excludes invalid GT, numerically invalid points, and triangle-boundary pixels. $e_p$ is axial depth error corrected by the angle between normal and viewing ray, and is not equated with exact Euclidean point-to-plane distance. Regions with fewer than three valid pixels are excluded from confidence regression. The current training call supervises confidence after geometric verification:
\begin{equation}
 \mathcal L_{\rm dyn}=\operatorname{mean}_{i\in\mathcal T_{\rm valid}}
 |\widetilde W_i-\operatorname{sg}(W_i^\star)|.
\end{equation}
The dynamic target is derived from predicted plane-depth error, not a binary label comparing the accuracy of plane and pixel estimates. The error scale tightens with training progress:
\begin{equation}
 \sigma_c(a)=\max\!\left(\Delta Z_{\rm range}[0.015(1-a)+0.0065a],0.1\right).
\end{equation}
For the GT-derived reliable-plane set $\mathcal P$ and the low-geometric-confidence set $\mathcal Q$, the auxiliary constraint is
\begin{equation}
 \mathcal L_{\rm aux}=
 \operatorname{mean}_{i\in\mathcal P}[0.8-\widetilde W_i]_+
 +\operatorname{mean}_{i\in\mathcal Q}[\widetilde W_i-0.2]_+.
\end{equation}
$\mathcal P$ is specified by offline planar labels in hard mode; in soft mode, the positive constraint is weighted by offline weights. $\mathcal Q$ comprises regions whose offline geometric confidence does not exceed $0.3$ and which contain sufficient pixels. Terms for empty sets are zero. Finally,
\begin{equation}
 \mathcal L_{\rm conf}=(0.3+0.7a)\mathcal L_{\rm dyn}+(1.5-a)\mathcal L_{\rm aux}.
\end{equation}

\subsection{Boundary supervision}
We sample five paired probes per shared edge on GT depth and its normal field. For probe $k$, define the displacement $\Delta\bm P_k=\bm P_{R,k}-\bm P_{L,k}$ between the two 3D points. The two absolute normal projections and edge statistic are
\begin{equation}
 \begin{gathered}
 h_{e,k}^{L}=|\Delta\bm P_k^{\mathsf T}\bm n_{L,k}^{\rm GT}|,\quad
 h_{e,k}^{R}=|\Delta\bm P_k^{\mathsf T}\bm n_{R,k}^{\rm GT}|,\\
 D_e=\operatorname{median}_k\max(h_{e,k}^{L},h_{e,k}^{R}).
 \end{gathered}
\end{equation}
We construct the discontinuity label using $y_e=\mathbf 1[D_e>\delta_e]$ and require valid GT depths for at least three probe pairs. Topological boundary edges are separately labeled as discontinuities. The label targets cross-edge geometric discontinuities rather than treating pure normal creases directly as depth discontinuities. Edge prediction uses positive-class-reweighted BCE with an additional sparsity term on the mean discontinuity probability:
\begin{equation}
 \mathcal L_{\rm edge}=\eta_{\rm cls}\mathcal L_{\rm BCE}+\eta_{\rm sp}\operatorname{mean}_e q_e.
\end{equation}
The positive-class weight over valid edges is the negative-to-positive sample ratio clipped to $[1,40]$; ordinary BCE is used when there are no positive samples. $\lambda_e$ in the main paper and the component coefficients here jointly represent the effective classification and sparsity weights, without double weighting.

\subsection{Loss weights and training schedules}
\label{supp:weights}
Loss-weight increases use smooth cosine transitions in training progress $a$. \Cref{supp:tab:loss_weights} gives the effective coefficients.
\begin{table}[!htbp]
 \centering
 \small
 \caption{Loss weights and training progress intervals.}
 \label{supp:tab:loss_weights}
 \footnotesize
 \setlength{\tabcolsep}{4pt}
 \renewcommand{\arraystretch}{1.12}
 \begin{tabular}{@{}p{0.26\columnwidth}p{0.14\columnwidth}p{0.52\columnwidth}@{}}
 \toprule
 Term & Weight & Progress schedule\\
 \midrule
 Pixel / final depth & $1$ & Throughout training\\
 Plane depth & $1$ & Throughout training\\
 Plane normal & $1$ peak & Rise: $0.15$--$0.40$; hold to $0.80$; end at $0.75$\\
 Confidence & $0.10$ peak & Rise: $0.05$--$0.15$; then hold\\
 Edge classification & $0.05$ & Throughout training\\
 Edge sparsity & $0.01$ & Throughout training\\
 \bottomrule
 \end{tabular}
\end{table}

We use Adam~\cite{suppbib:kingma2015adam}. The no-normal-supervision ablation sets the plane-normal loss weight to zero.

\subsection{Baseline training and inference}
\label{supp:comparison_training}
Original PatchmatchNet and DPG-MVS use the same number of training epochs to assess the contribution of the added regional plane branch. Other comparison methods follow their respective official training protocols and are trained on our training split after data-interface adaptation. All methods use the test samples and evaluation definitions specified in the main paper, and all tabulated results are from our common evaluation.

All six methods on ENRICH-Aerial use test-batch statistics for BatchNorm.

\section{Gradient paths and inference}
\label{supp:gradients}
\Cref{supp:tab:gradient_paths} summarizes the stop-gradient interfaces.
\begingroup
\setlength{\intextsep}{3pt}
\begin{table}[H]
 \centering
 \small
 \caption{Detached interfaces and their training roles.}
 \label{supp:tab:gradient_paths}
 \footnotesize
 \setlength{\tabcolsep}{4pt}
 \renewcommand{\arraystretch}{1.12}
 \begin{tabular}{@{}p{0.34\columnwidth}p{0.58\columnwidth}@{}}
 \toprule
 Detached interface & Training role\\
 \midrule
 Pixel depth, features, view weights & Block plane-loss gradients to the pixel backbone\\
 Matching costs and 5D evidence & Block gate gradients through feature warping\\
 Edge probabilities at gate input & Edge head trains via boundary supervision\\
 Hidden state at confidence input & Block confidence-loss gradients to the geometric encoder at this input\\
 Confidence target and plane-loss weights & Fix the targets and loss weights during backpropagation\\
 Fused depth at Stage 0 input & Block refinement-loss gradients to plane geometry\\
 \bottomrule
 \end{tabular}
\end{table}
\endgroup

Dynamic confidence targets, GT-fitted normals, and cross-edge labels are used during training. Inference uses images, cameras, fixed 2D topology, depth bounds, and predicted geometry and confidence. Sec.~\ref{supp:preprocessing} describes the GT-assisted ENRICH-Aerial preparation of crops and depth bounds.

\section{Additional evaluation}
\label{supp:evaluation}
\subsection{Cross-Check intervention region}
\label{supp:intervention}
Let $\mathcal V_i$ be the valid GT pixels covered by triangles in image $i$, and let $W_{\rm pre}$ and $W_{\rm post}$ be the confidences before and after Cross-Check (Sec.~\ref{supp:verification}). The plane-to-pixel switches are
\begin{equation}
 \Omega_{\mathrm{CC},i}=\{p\in\mathcal V_i:\ W_{\rm pre}(p)\geq\tau_W>W_{\rm post}(p)\}.
 \label{supp:eq:cc_intervention}
\end{equation}

\subsection{Area and relative gain}
\label{supp:intervention_metrics}
Let $E_\pi$ and $E_p$ be the plane and pixel MAE on the same switched pixels.
\begin{equation}
 A_i=100\frac{|\Omega_{\mathrm{CC},i}|}{|\mathcal V_i|},\qquad
 \operatorname{Gain}=100\frac{E_\pi-E_p}{E_\pi}.
\end{equation}
Area is computed per image, each group row averages its scans equally, and Gain is computed from the two aggregate MAEs in that row.

\begin{figure*}[!t]
\centering
 \small
\includegraphics[width=\textwidth,height=0.5\textheight,keepaspectratio]{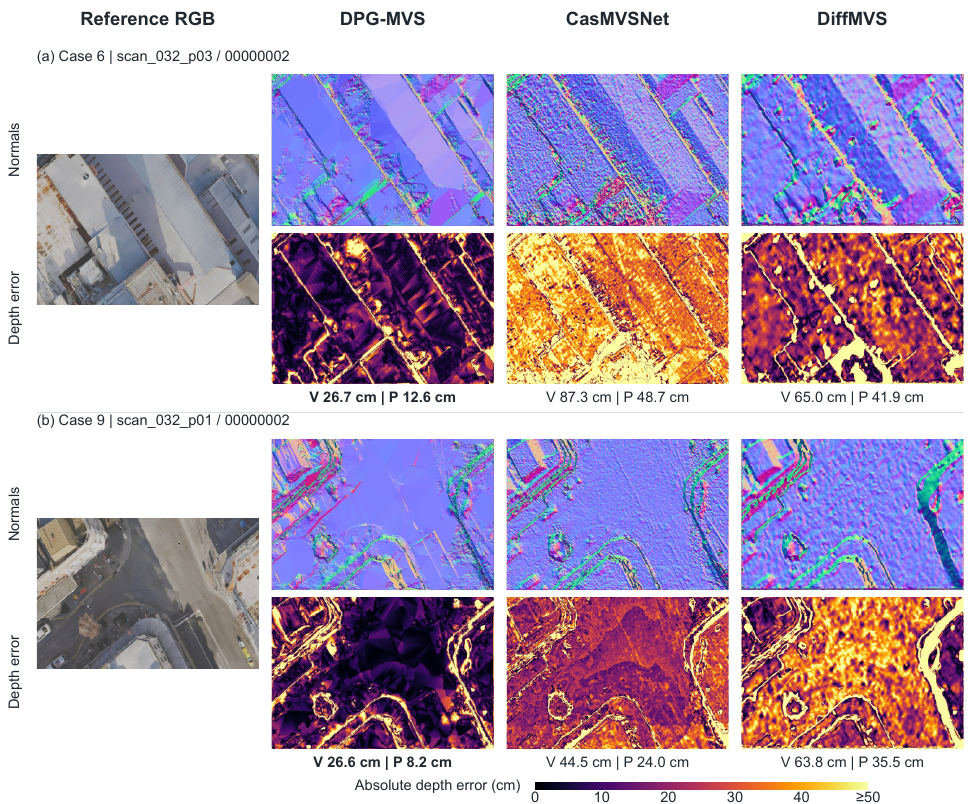}
\caption{Qualitative comparison on ENRICH-Aerial. Each case shows reference RGB and, for each method, surface normals and absolute depth errors. DPG-MVS uses hybrid normals; baselines use depth-derived normals. All error maps share the Inferno colormap and a 0--50 cm display range. V and P are depth MAE (cm) over the entire evaluation crop and its fixed GT-derived planar region, respectively. The examples are favorable cases (6 and 9).}
\label{supp:fig:enrich_qualitative}
\end{figure*}

\Needspace{10\baselineskip}
\subsection{Cross-Check results}
\label{supp:grouped_reports}
\begingroup
\setlength{\intextsep}{3pt}
\begin{table}[H]
\centering
 \small
\caption{WHU-MVS Stage~1 Cross-Check. Area is the percentage of valid triangle-covered pixels switched to pixel depth. MAE and Gain use those pixels only. Groups 009, 010, and 012 contain 4, 3, and 2 scans, respectively. Overall uses all test images.}
\label{supp:tab:cc_intervention}
\footnotesize
\setlength{\tabcolsep}{3pt}
\begin{tabular*}{\columnwidth}{@{\extracolsep{\fill}}lcccc@{}}
\toprule
 & Area & \multicolumn{2}{c}{MAE (m)$\downarrow$} & Gain\\
\cmidrule(lr){3-4}
Group & (\%) & Plane & Pixel & (\%)\\
\midrule
009 & 4.16 & 0.4194 & 0.3526 & 15.93\\
010 & 3.67 & 0.4530 & 0.3688 & 18.59\\
012 & 2.40 & 0.3955 & 0.3435 & 13.15\\
\midrule
Overall & 3.61 & 0.4253 & \textbf{0.3559} & \textbf{16.32}\\
\bottomrule
\end{tabular*}
\end{table}
\endgroup

\subsection{Same-scale depth comparison}
\label{supp:pixel_fusion}
Main-paper Table~3 compares pixel depth, initialized and propagated plane depths, and the selected depth at Stage~1 using the same valid-GT domain and fixed planar and non-planar masks (Sec.~\ref{supp:gt_planar_masks}).

\subsection{ENRICH-Aerial regional results}
\label{supp:enrich_diagnostics}
\Cref{supp:tab:enrich_regions} reports regional MAE over six crops per scan. ET-MVSNet has lower MAE than DPG-MVS in six regions and exceeds $1\,\mathrm{m}$ on scans 030--033. GeoMVSNet's MAE ranges from $0.62$ to $3.38\,\mathrm{m}$ across these regions.

\begin{table}[!htbp]
 \centering
 \small
 \caption{ENRICH-Aerial regional depth MAE (m) using each method's main-table configuration.}
 \label{supp:tab:enrich_regions}
 \footnotesize
 \setlength{\tabcolsep}{3pt}
 \begin{tabular*}{\columnwidth}{@{\extracolsep{\fill}}lrrr@{}}
 \toprule
 Region & ET-MVSNet & GeoMVSNet & DPG-MVS\\
 \midrule
 scan\_025 & 0.1290 & 0.6231 & 0.1597\\
 scan\_026 & 0.1608 & 0.6506 & 0.1859\\
 scan\_027 & 0.1562 & 0.7178 & 0.1815\\
 scan\_028 & 0.6936 & 0.9457 & 0.1634\\
 scan\_029 & 0.9999 & 1.1713 & 0.1591\\
 scan\_030 & 1.7872 & 1.6918 & 0.2028\\
 scan\_031 & 3.1276 & 3.3798 & 0.3384\\
 scan\_032 & 3.8411 & 3.3014 & 0.2659\\
 scan\_033 & 1.3090 & 1.6932 & 0.2178\\
 scan\_034 & 0.1636 & 0.6394 & 0.1646\\
 scan\_035 & 0.2097 & 0.7457 & 0.2184\\
 scan\_036 & 0.1456 & 0.6337 & 0.1684\\
 \bottomrule
 \end{tabular*}
\end{table}

The two qualitative examples in \cref{supp:fig:enrich_qualitative} come from a gain-ranked gallery.

\subsection{Target-ray alignment ablation}
\label{supp:ray_alignment}
On 720 WHU-MVS test views, we replace each neighbor's target-ray intersection depth with its own-centroid depth at inference, holding the trained weights fixed as in main-paper Table~4. Full-image MAE changes from $0.2066$ to $0.2173\,\mathrm{m}$.

\subsection{Depth-derived normal comparison}
\label{supp:normal_checks}
DPG-MVS predicts analytical plane normals and uses them in selected regions of its final hybrid-normal output. For a common representation, \cref{supp:tab:depth_normal_comparison} uses normals computed from each method's final depth.

\begin{table}[!htbp]
\centering
 \small
\caption{Angular error (mean / median, degrees) on fixed GT-planar regions. Normals for all methods and GT reference normals are derived from depth at the final output scale.}
\label{supp:tab:depth_normal_comparison}
\footnotesize
\setlength{\tabcolsep}{3pt}
\begin{tabular*}{\columnwidth}{@{\extracolsep{\fill}}lcc@{}}
\toprule
Method & WHU-MVS & ENRICH-Aerial\\
\midrule
PatchmatchNet & 10.91 / 8.52 & 24.49 / 21.67\\
CasMVSNet & 9.49 / 7.15 & 18.70 / 15.82\\
GeoMVSNet & 13.72 / 8.87 & 52.80 / 53.70\\
ET-MVSNet & 11.85 / 7.66 & 24.02 / 22.62\\
DiffMVS & 6.62 / 4.88 & 15.34 / 11.56\\
DPG-MVS & 7.03 / 4.93 & 15.96 / 11.46\\
\bottomrule
\end{tabular*}
\end{table}

\subsection{Gate statistics and interventions}
\label{supp:gate_behavior}
We analyze all three recorded WHU-MVS propagation iterations. Eligible target triangles have at least four Stage~1 pixels, valid candidate indices and gate distributions, and no dead end in either branch. For TV and top-1 statistics, we sum weights for repeated candidate IDs and normalize the resulting distributions. For weights $a_{ik}^{z,(\ell)}$ and $a_{ik}^{n,(\ell)}$ over distinct IDs,
\begin{equation}
 \operatorname{TV}_i^{(\ell)}=\tfrac12\sum_k|a_{ik}^{z,(\ell)}-a_{ik}^{n,(\ell)}|.
 \label{supp:eq:gate_tv}
\end{equation}
Mean TV averages valid regions; top-1 disagreement excludes ties within $10^{-7}$.

For the fixed-state comparison, Shared-Z and Shared-N use the recorded depth or normal gate weights in both branches, respectively, before residual updates. The comparison retains all original neighbors and their recorded depth fallbacks, uses the original gate weights, and leaves subsequent inference untouched. Pixel-weighted depth MAE is computed on eligible targets with fixed Stage~1 GT-planar labels.

\subsection{Fixed GT-planar evaluation masks}
\label{supp:gt_planar_masks}

\paragraph{Offline geometric labels.}
We construct planar evaluation regions from GT depth and the fixed image triangulation, independently of model predictions. The same procedure is implemented for WHU-MVS and ENRICH-Aerial. At full image resolution, valid positive GT depths are back-projected using the reference-camera intrinsics. For the confidence calculation, pixels at depth discontinuities exceeding $0.25\,\mathrm{m}$ are excluded when they also lie within a triangle-boundary neighborhood obtained by one $3\times3$ dilation. An orthogonal least-squares plane is fitted to the remaining 3D points in each triangle with at least three valid points. Let $N_i$ be their number and $\bar\delta_i^{\perp}$ their mean absolute point-to-plane distance. The offline geometric confidence is
\begin{equation}
\begin{aligned}
c_i^{\mathrm{GT}} &= \left[1+\left(\bar\delta_i^{\perp}/\sigma_i\right)^2\right]^{-1},\\
\sigma_i &= 0.05\,\mathrm{m}\left(1+1.5\exp(-N_i/30)\right).
\end{aligned}
\end{equation}
Invalid fits receive zero confidence; $c_i^{\rm GT}$ is stored as \texttt{tri\_initial\_conf}, not used as network confidence.

\paragraph{Depth-residual criterion.}
The offline plane-fitting routine also fits planes to GT geometry and renders their depths over the original triangles. For each triangle, $e_i^{95}$ is the 95th percentile of absolute differences between the rendered plane depth and GT depth, over pixels where both depths are positive. Thus, $e_i^{95}$ measures axial depth error in meters, rather than orthogonal point-to-plane distance. It is stored as \texttt{tri\_svd\_err95}. The binary triangle label, implemented as \texttt{is\_gt\_planar}, is
\begin{equation}
b_i^{\mathrm{GT}}=\mathbf{1}\!\left[c_i^{\mathrm{GT}}>0.60\ \land\ e_i^{95}<0.08\,\mathrm{m}\right].
\end{equation}

\paragraph{Pixel masks and evaluation scales.}
Let $t_s(p)$ be the triangle index at pixel $p$ and scale $s$, and let $V_s$ be the valid-GT evaluation domain. The planar evaluation mask is
\begin{equation}
M_s^{\mathrm{plane}}=\{p\in V_s:\ t_s(p)\text{ is valid},\ b_{t_s(p)}^{\mathrm{GT}}=1\}.
\end{equation}
The same triangle labels are mapped to the Stage~1 and Stage~0 index maps. If a native Stage~0 index map is unavailable, the Stage~1 binary mask is upsampled by nearest-neighbor interpolation and intersected with the Stage~0 valid-GT mask. Baseline evaluators reuse masks exported from this same construction. Non-planar depth evaluation uses the complement $V_s\setminus M_s^{\mathrm{plane}}$, including valid-GT pixels outside labeled planar triangles. Depth metrics do not erode these masks. Normal evaluation additionally applies its boundary erosion and normal-validity checks; the WHU normal-evaluation script defaults to a one-pixel erosion radius.

These GT-derived masks are fixed across methods, independent of network confidence, $\tau_W$, and Cross-Check. They define evaluation regions only; inference selects planes using predicted reliability.

\Needspace{16\baselineskip}
\section{Computational Cost and Implementation Efficiency}
\label{supp:computational_cost}

\begin{table}[H]
\centering
 \small
\caption{Steady-state peak CUDA allocated memory on WHU-MVS (Tesla V100-SXM2-16GB, batch size 1, five views). DPG-MVS uses its default inference configuration with Cross-Check enabled. Lower is better.}
\label{tab:efficiency}
\renewcommand{\arraystretch}{1.10}
\begin{tabular}{lc}
\toprule
Method & Peak allocated (GiB)$\downarrow$ \\
\midrule
PatchmatchNet & \textbf{0.199} \\
CasMVSNet & 0.840 \\
GeoMVSNet & 0.980 \\
ET-MVSNet & 0.456 \\
DiffMVS & 0.225 \\
DPG-MVS & 0.218 \\
\bottomrule
\end{tabular}
\end{table}

\paragraph{Computational efficiency.}
With Cross-Check disabled, DPG-MVS takes $282.4\,\mathrm{ms}$ per reference image, comparable to DiffMVS ($262.9\,\mathrm{ms}$) and GeoMVSNet ($246.3\,\mathrm{ms}$).

\paragraph{Measurement protocol.}
All experiments were conducted on the WHU-MVS test set using the same Tesla V100-SXM2-16GB GPU, with five views and batch size $1$. Timing averages $720$ reference images, synchronizes CUDA around the forward call, and excludes data loading, evaluation, offline CDT/SVD, and point-cloud fusion. Allocated memory excludes GT/masks and is measured after 20 warm-ups and peak reset. Baselines report one warmed forward; DPG-MVS reports the full traversal peak, so memory sampling windows are not strictly identical.

\section{UseGeo evaluation}
\label{supp:usegeo_evaluation}
UseGeo~\cite{suppbib:nex2024usegeo} provides real UAV imagery with LiDAR-derived reference depth. We use Datasets~1 and~2 for training and validation, with 426 training and 16 validation reference views. Each sample contains one reference image and four source images at $1984\times1312$ pixels.

\begin{figure*}[p]
 \centering
 \small
 \includegraphics[width=\linewidth,height=0.87\textheight,keepaspectratio]{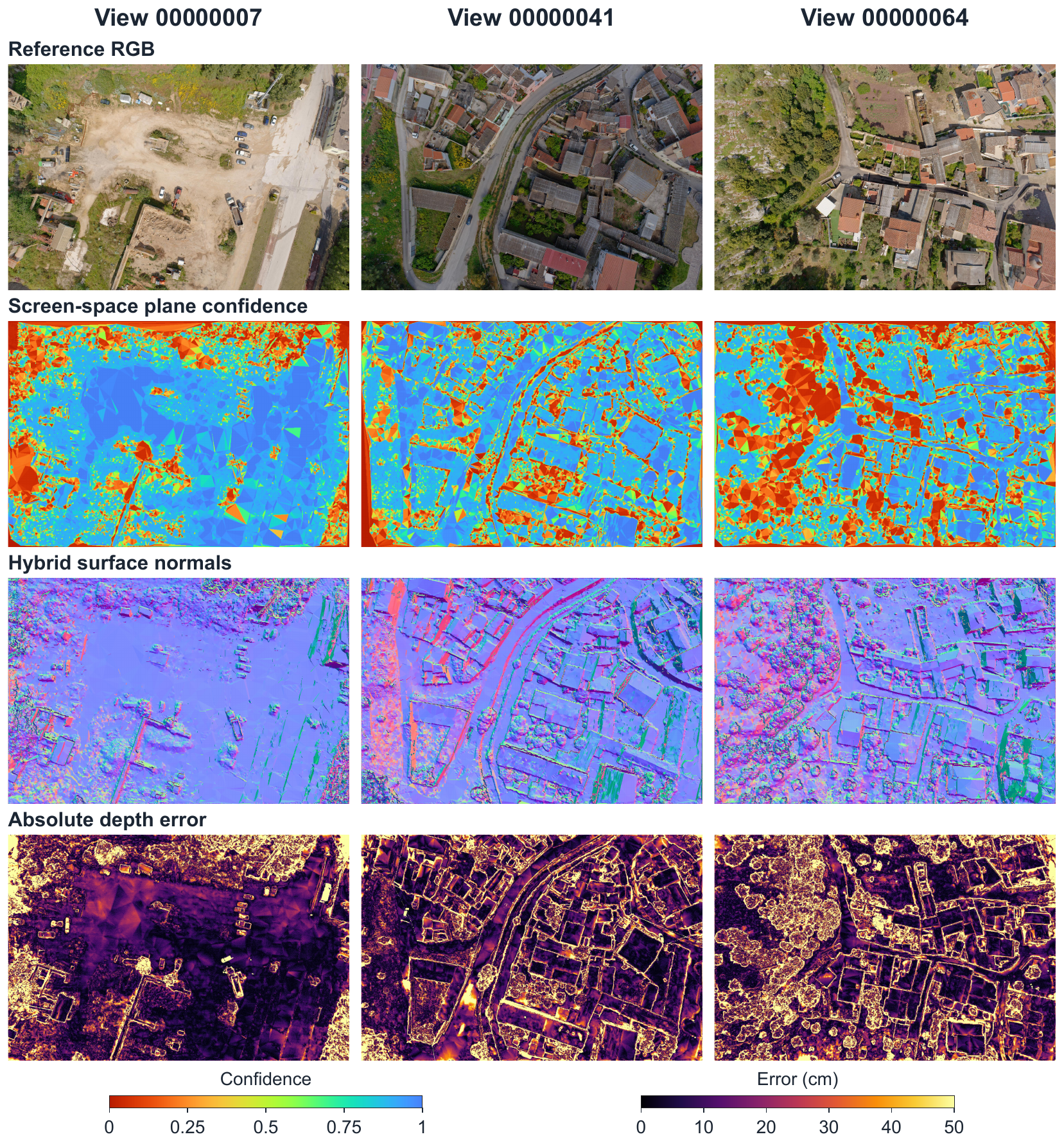}
 \caption{Qualitative results of DPG-MVS on three urban views from UseGeo Dataset~3. Each column shows one view. From top to bottom, the rows show the reference RGB image, the screen-space plane confidence, the final hybrid surface normals, and the absolute depth error clipped at 50\,cm. The confidence scale runs from 0 (red) to 1 (blue).}
 \label{fig:usegeo_qualitative}
\end{figure*}

Following the urban-scene focus of IMGTR~\cite{suppbib:hu2021imgtr}, we select 120 reference views from urban scenes in Dataset~3 before evaluating any method. All three methods are evaluated on this fixed test split with shared valid-depth and ground-truth planar masks. Table~\ref{tab:usegeo_selected} reports MAE averaged over test views with valid pixels in each region. Figure~\ref{fig:usegeo_qualitative} shows qualitative results on three test views.

\begin{table}[!htbp]
 \centering
 \small
 \caption{Depth MAE (m) on the fixed 120-view urban test split of UseGeo Dataset~3.}
 \label{tab:usegeo_selected}
 \setlength{\tabcolsep}{4pt}
 \begin{tabular}{@{}lcc@{}}
 \toprule
 Method & Full-image MAE $\downarrow$ & Planar MAE $\downarrow$\\
 \midrule
 DPG-MVS & \textbf{0.4325} & \textbf{0.1500}\\
 DiffMVS & 0.4881 & 0.1650\\
 PatchmatchNet (orig.) & 0.4584 & 0.1623\\
 \bottomrule
 \end{tabular}
\end{table}

\clearpage
\clearpage

\balance

\end{document}